\documentclass[journal]{IEEEtran}
\usepackage{amsmath}
\usepackage{amssymb}
\usepackage{mathtools}
\usepackage{amsthm}
\usepackage{microtype}
\usepackage{graphicx}
\usepackage{booktabs}
\usepackage{multirow}
\usepackage{placeins}
\usepackage{array}
\usepackage{xcolor}
\usepackage{tikz}
\usetikzlibrary{arrows.meta,positioning,calc}
\usepackage{algorithm}
\usepackage{algorithmic}
\usepackage{comment}
\usepackage{titlesec}
\usepackage{caption}

\usepackage{hyperref}
\usepackage[capitalise]{cleveref}

\crefname{figure}{Fig.}{Figs.}
\Crefname{figure}{Figure}{Figures}

\crefname{equation}{}{}
\Crefname{equation}{Equation}{Equations}

\newcommand{\fm}{HERMES}

\DeclareRobustCommand{\chg}[1]{\ifvmode\leavevmode\fi{\color{blue}#1}}

\renewcommand{\thesection}{\arabic{section}} 
\renewcommand{\thesubsection}{\thesection.\arabic{subsection}} 
\renewcommand{\thesubsubsection}{\thesubsection.\arabic{subsubsection}} 

\titleformat{\section} 
    {\large\bfseries} 
    {\thesection} 
    {0.75em} 
    {} 
    
\titleformat{\subsection} 
    {\normalsize\bfseries} 
    {\thesubsection} 
    {0.75em} 
    {} 
    
\titleformat{\subsubsection} 
    {\normalsize\bfseries} 
    {\thesubsubsection} 
    {0.75em} 
    {} 
    
\renewcommand{\thetable}{\arabic{table}} 
\renewcommand{\tablename}{Table} 

\renewcommand{\thefigure}{\arabic{figure}} 
\renewcommand{\figurename}{Figure} 

\begin{document}

\title{HERMES: A Pre-trained Foundation Model\\for Intraday Forecasting}
\author{Alexandros Iosifidis
\thanks{A. Iosifidis is with the ELLIS Institute Finland and the Data Science Research Centre, Tampere University, Finland. e-mail: alexandros.iosifidis@tuni.fi.}
}

\maketitle

\begin{abstract}
Forecasts of intraday volatility and volume are central to trade execution and risk control, and one-minute bars are the most widely available data for such forecasts. At the same time, the price levels, volatility and volume of different stocks differ by orders of magnitude and their statistical properties change over time, which commonly leads to stock-specific or task-specific models. In this paper, we introduce \fm{}, a Transformer encoder pre-trained on 22.5 years of one-minute bars of the 500 most traded US stocks. It uses a scale-free input window representation and a daily context token, which allow a single model to serve nearly 2,000 stocks without stock-specific calibration, and learns quantiles of path functionals (the highest high, the lowest low, the close, the volume and the realized volatility) over horizons of 5 to 60 minutes. In our experiments on intraday volatility and volume forecasting over a chronologically held-out 17-month period, we show that fine-tuned \fm{} is better than its competition on next-hour forecasts, and it has the lowest error among the supervised methods on rest-of-day forecasts.
\end{abstract}


\IEEEpeerreviewmaketitle

\section{Introduction}\label{sec:intro}
Forecasts of intraday volatility and volume are central to trade execution, risk control and market making. The most widely available data for these forecasts are one-minute bars, i.e., the open, high, low, and close prices, and the traded volume, of a stock in every minute. In intraday forecasting, a model makes a prediction at a decision minute given the most recent bars of a stock for horizons from a few minutes to the end of the session. Joint modeling of many stocks is difficult, as scale differences can dominate the learning process, extreme returns violate standard distributional assumptions, and non-stationarity reduces the reliability of patterns learned from historical data.

\begin{figure}[t]
\centering
\includegraphics[width=\columnwidth]{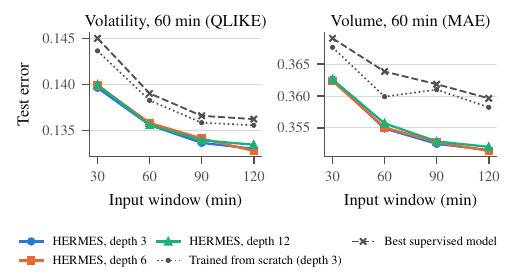}
\vspace{-1.6em}
\caption{Test error of fine-tuned \fm{} models versus the input window for three depths, compared with the best supervised model (selected on validation for each window) and the depth-3 network trained from scratch.}\label{fig:teaser}
\end{figure}

A common approach is to build stock-specific or task-specific models, such as Heterogeneous Autoregressive (HAR)-type regressions  \cite{corsi2009har} or neural networks on hand-made features. However, there is evidence for universal features in price formation, e.g., Sirignano and Cont~\cite{sirignano2019universal} showed that a neural network trained on pooled data
from a diverse set of stocks can outperform stock-specific models. Foundation models have since been built for order book messages and trade events \cite{nagy2023lobs5,li2025mars,linna2025lobert,kawawa2026tradefm}, for candlesticks of many markets and frequencies \cite{shi2026kronos}, and for generic time-series \cite{das2024timesfm,ansari2024chronos,woo2024moirai}, following the pre-training and fine-tuning paradigm of language models. However, no existing work has shown that large-scale pre-training on one-minute bars can produce a single market representation that transfers across intraday forecasting tasks, market regimes, and stocks while outperforming specialized supervised models.

\begin{figure*}[t]
\centering
\resizebox{\textwidth}{!}{
\definecolor{bcBlue}{HTML}{2a78d6}\definecolor{bcOrange}{HTML}{eb6834}
\definecolor{bcGreen}{HTML}{1baf7a}\definecolor{bcInk}{HTML}{0b0b0b}\definecolor{bcMuted}{HTML}{52514e}
\begin{tikzpicture}[
  font=\footnotesize, >={Stealth[length=4pt]}, line width=0.5pt,
  box/.style={draw=bcMuted, rounded corners=2pt, align=center, inner sep=4pt, fill=white},
  tok/.style={draw, minimum width=8pt, minimum height=14pt, inner sep=0pt, rounded corners=0.8pt},
  lab/.style={align=center, text=bcMuted, font=\scriptsize}]
\node[box, minimum width=2.5cm, minimum height=2.2cm] (raw) at (0,0) {};
\node[anchor=north, font=\footnotesize\bfseries] at (raw.north) {1-minute bars};
\foreach \i/\lo/\o/\c/\hi in {0/0.10/0.30/0.55/0.70, 1/0.35/0.55/0.40/0.80, 2/0.20/0.40/0.25/0.55,
                               3/0.15/0.25/0.60/0.75, 4/0.45/0.60/0.85/0.95, 5/0.55/0.85/0.70/1.00,
                               6/0.40/0.70/0.50/0.80} {
  \pgfmathsetmacro{\x}{-0.9+0.3*\i}
  \draw[bcMuted] (\x,-0.62+1.0*\lo) -- (\x,-0.62+1.0*\hi);
  \pgfmathparse{\c>\o ? 1 : 0}
  \ifnum\pgfmathresult=1
    \filldraw[draw=bcBlue, fill=bcBlue!35] (\x-0.08,-0.62+1.0*\o) rectangle (\x+0.08,-0.62+1.0*\c);
  \else
    \filldraw[draw=bcOrange, fill=bcOrange!35] (\x-0.08,-0.62+1.0*\c) rectangle (\x+0.08,-0.62+1.0*\o);
  \fi}
\node[lab, anchor=north] at ([yshift=-1pt]raw.south) {One stock, minutes $t_0{-}L{+}1..t_0$};
\node[box, right=0.5cm of raw, minimum height=2.2cm, text width=3.35cm] (norm) {%
  \textbf{Scale-free window representation:}\\[2pt]
  $o,h,l,c \mapsto \log(p/P_0)/\sigma$\\[1pt]
  standardized $\log(1{+}v)$\\[1pt]
  traded flag, time of day\\[4pt]
  \textbf{Daily context}: $\sigma$ and volume\\ of the previous 20 days};
\draw[->, bcMuted] (raw) -- (norm);
\coordinate (t0) at ($(norm.east)+(0.75,0.0)$);
\foreach \k in {0,...,5} \node[tok, draw=bcBlue, fill=bcBlue!25] (m\k) at ($(t0)+(0.32*\k,0)$) {};
\node at ($(t0)+(1.97,0)$) {$\cdots$};
\foreach \k in {0,...,3} \node[tok, draw=bcOrange, fill=bcOrange!30] (q\k) at ($(t0)+(2.3+0.32*\k,0)$) {};
\node[tok, draw=bcGreen, fill=bcGreen!30] (cx) at ($(t0)+(3.65,0)$) {};
\node[lab, anchor=south] at ($(t0)+(0.95,0.3)$) {$L$ minute tokens};
\node[lab, anchor=south] at ($(t0)+(2.78,0.3)$) {4 queries};
\node[lab, anchor=south] at ($(t0)+(3.65,0.3)$) {context};
\node[lab, anchor=north, text width=4.8cm] at ($(t0)+(1.85,-0.35)$)
  {$\mathrm{Linear}(7{\to}256)$ + position from $t_0$;\\ one query per horizon $h\in\{5,15,30,60\}$ min};
\draw[->, bcMuted] (norm.east |- m0.west) -- ($(m0.west)+(-0.08,0)$);
\node[box, minimum height=2.2cm, minimum width=2.0cm, fill=bcBlue!6] (enc) at ($(norm.east)+(6.75,0)$) {%
  \textbf{Transformer}\\\textbf{encoder}\\[3pt] pre-LN, $d{=}256$\\ 8 heads\\ $N\in\{3,6,12\}$ layers};
\draw[->, bcMuted] ($(cx.east)+(0.08,0)$) -- (enc.west |- cx.east);
\node[box, anchor=west, text width=3.6cm, fill=bcOrange!7] (pre) at ($(enc.east)+(0.75,0.72)$) {%
  \textbf{Pre-training}: per query, quantiles 0.1, 0.5, 0.9 of hh, ll, close, volume, RV};
\node[box, anchor=west, text width=3.6cm, fill=bcGreen!8] (ft) at ($(enc.east)+(0.75,-0.72)$) {%
  \textbf{Transfer}: query outputs $\to$ task head};
\draw[->, bcMuted] (enc.east) -- ++(0.35,0) |- (pre.west);
\draw[->, bcMuted] (enc.east) -- ++(0.35,0) |- (ft.west);
\end{tikzpicture}}
\vspace{-0.4em}
\caption{Overview of the \fm{} architecture.}
\label{fig:arch}
\end{figure*}
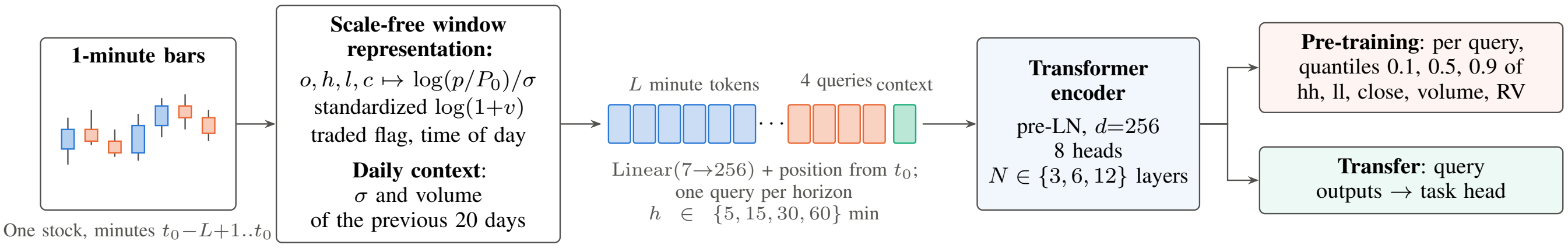

In this paper we address this question by introducing the Heterogeneous Econometric Representation Model for Efficient Signals (\fm{}), a pre-trained foundation model for one-minute stock bars. \fm{} expresses every window of one-minute bars in scale-free units, adds the stock's normal state as a context token, and learns quantiles of five path functionals of the next 5 to 60 minutes through dedicated query tokens of a Transformer encoder \cite{vaswani2017attention}. This leads to a single model that serves nearly 2,000 stocks without stock-specific calibration and that transfers to intraday forecasting tasks, such as volatility and volume prediction. We make the following contributions:
\begin{itemize}
\item We propose a scale-free window representation whose price features and price targets are invariant to the price level and to the volatility scale of a stock, together with a daily context token that restores the stock's normal state.

\item We provide a set of \fm{} models with input windows of 30 to 120 minutes, pre-trained on up to 57.7 million distinct windows per epoch from 22.5 years of one-minute bars.\footnote{Code and models produced for this work can be found in \protect\url{https://github.com/IosifidisAlekos/HERMES}.}

\item We show how \fm{}' representations can be transferred to downstream tasks with a linear prediction head, with fine-tuning from the linear head, and with a prediction head on the model's own quantile forecasts.

\item We conduct extensive experiments on intraday volatility and volume forecasting over a chronologically held-out 17-month test period, against the same network trained from scratch, six supervised models and six pre-trained time-series foundation models. With all training samples, fine-tuned \fm{} is better than its competition on next-hour forecasts, and it has the lowest error among the supervised methods on rest-of-day forecasts. 
\end{itemize}


\section{Related Work}\label{sec:related}
Here we focus on volatility, (mid-)price direction, and volume forecasting and on foundation models for market data. We describe the market data concepts used in this paper and other relevant related work in \cref{app:related}.

The HAR model \cite{corsi2009har} combines realized volatility over several past horizons in a linear model for realized-volatility forecasting. For mid-price direction prediction from limit order book (LOB) data, Ntakaris et al.~\cite{ntakaris2018benchmark} introduced the FI-2010 benchmark data set, and several deep learning models learn features from the order book, such as convolutional neural networks \cite{tsantekidis2017cnn}, recurrent neural networks \cite{tsantekidis2017lstm}, Neural Bag-of-Features \cite{passalis2017nbof}, the Temporal Attention-Augmented Bilinear Network (TABL) \cite{tran2019tabl}, and DeepLOB \cite{zhang2019deeplob}. Adaptive Input Normalization \cite{passalis2020dain,tran2020normalization} learns how to normalize the input series in a data-driven manner for addressing the non-stationarity of financial time-series data. A large-scale benchmark in~\cite{prata2024lob} evaluated fifteen LOB-based models and found substantial performance degradation under unseen market conditions, highlighting the importance of temporal generalization and out-of-time evaluation. These models are typically trained for one stock at a time or a small set of similar stocks using order book data or derived handcrafted features.
Transfer learning has also been studied for financial time series. Fons et al.~\cite{fons2021augmenting} pre-trained a model on the S\&P 500 and transferred its representations to stock classification, together with data augmentation in the learned feature space. Beyond financial forecasting,~\cite{fons2024ihypertime} proposed implicit neural representations and a hypernetwork for interpretable time-series generation, modeling different financial market properties including trend-seasonality decomposition.

Time-series foundation models such as TimesFM \cite{das2024timesfm}, Chronos \cite{ansari2024chronos,ansari2025chronos2} and Moirai \cite{woo2024moirai} are pre-trained on large collections of time-series and are able to perform zero-shot forecasting for new series. Design choices include patching \cite{nie2023patchtst}, reversible instance normalization \cite{kim2022revin} and inverted variate tokens \cite{liu2024itransformer}. In market microstructure, LOBS5 \cite{nagy2023lobs5}, MarS \cite{li2025mars} and TradeFM \cite{kawawa2026tradefm} are generative models of order flow, and LOBERT \cite{linna2025lobert} adapts BERT \cite{devlin2019bert} to order book messages and fine-tunes the encoder for next-message and mid-price prediction. These works show that market data can be modeled as a structured sequence of events. Closest to our setting, Kronos \cite{shi2026kronos} tokenizes candlesticks, i.e., bars that also include the traded amount, and generates them autoregressively. In contrast, \fm{} is an encoder that learns from one-minute bars and is evaluated through downstream task transfer against purely supervised models and other foundation models that receive the same daily reference, rather than through generative fidelity.

This distinction is particularly important in financial markets. In modalities such as text and images, generated outputs can retain their usefulness whenever similar semantic content is required, provided that their factual accuracy and informativeness are verified. By contrast, stochastic market-message generation produces plausible future scenarios whose predictive relevance expires once the corresponding forecast horizon has passed. Therefore, the practical value of a generative financial foundation model should be assessed primarily by whether its learned representations improve predictive performance on downstream tasks, rather than by generative fidelity alone.


\section{Methodology}\label{sec:method}
\fm{} is a Transformer encoder pre-trained on scale-free windows of one-minute bars to predict quantiles of path functionals at several horizons. Its architecture is illustrated in \cref{fig:arch}. A sample is defined by a stock-day, a decision minute $t_0$ and the input window $\mathcal{W}=\{t_0-L+1,\dots,t_0\}$ of bars $(o_t,h_t,l_t,c_t,v_t)$. The model learns the conditional quantiles $q_\tau(y_h\mid x_{\mathcal{W}},\kappa)$ of path functionals $y_h$ of the next $h$ minutes (see \cref{sec:targets}), given the scale-free window representation $x_{\mathcal{W}}$ and the daily context $\kappa$, for horizons $h\in\mathcal{H}=\{5,15,30,60\}$, and quantile levels $\tau\in\{0.1,0.5,0.9\}$. The input window covers bars of 30 to 120 minutes. By learning these quantiles, the model forms a representation of the state of the stock, which can be transferred to downstream tasks.

\subsection{Scale-Free Input Window Representation}\label{sec:features}
The price levels, the volatility, and the volume of one-minute bars vary widely across stocks and over time. To address this heterogeneity, we express every window in scale-free units. We use the following notation:
\begin{itemize}
\item $c_{t_0}$ denotes the closing price of the final one-minute bar in the input window.
\item $r_t=\log c_t-\log c_{t-1}$ is the one-minute log return.
\item $\sigma$ denotes the volatility of the window and is calculated as $\mathrm{std}_{t\in\mathcal{W}}(r_t)$.
\item $v_t$ denotes the trading volume of the one-minute bar at time $t$, and $\mu_v$ and $s_v$ represent the mean and the standard deviation of $\log(1+v_t)$ over the window.
\end{itemize}
Each minute $t\in\mathcal{W}$ is represented by the seven values in \cref{tab:features}, with values clipped to $[-50,50]$. As shown in \cref{app:proof}, the price features provide limited information on the price level and on the volatility scale of a stock, i.e., they do not change when all prices of the stock are multiplied by a constant or when all its log returns are multiplied by a constant. This is why we provide the stock's normal state to the model through the daily context described next, which allows a single model to serve stocks with very different prices and volatility.

\begin{table}[t]
\caption{Representation of a minute $t\in\mathcal{W}$ by seven values.}
\label{tab:features}
\centering
\footnotesize
\setlength{\tabcolsep}{4pt}
\resizebox{\columnwidth}{!}{%
\begin{tabular}{@{}l l >{\raggedright\arraybackslash}p{0.45\columnwidth}@{}}
\toprule
Name & Expression & Description \\
\midrule
Open & $\log(o_t/c_{t_0})/\sigma$ & Open relative to the last close, in units of $\sigma$ \\
High & $\log(h_t/c_{t_0})/\sigma$ & High relative to the last close, in units of $\sigma$ \\
Low & $\log(l_t/c_{t_0})/\sigma$ & Low relative to the last close, in units of $\sigma$ \\
Close & $\log(c_t/c_{t_0})/\sigma$ & Close relative to the last close, in units of $\sigma$ \\
Volume & $\tilde v_t=\frac{\log(1+v_t)-\mu_v}{s_v}$ & Standardized log volume \\
Traded flag & $\mathbb{I}[v_t>0]$ & 1 if the stock traded in the minute, else 0 \\
Session position & $\tau_t=m_t/T$ & Minutes since the open $m_t$ over the session length $T$ \\
\bottomrule
\end{tabular}
}
\end{table}

\subsection{Daily Context}\label{sec:context}
Since the scale-free window representation removes the scale of the stock's volatility and volume, \fm{} receives this information through four context scalars $\kappa\in\mathbb{R}^4$, i.e., the window's volatility and volume relative to their means over the stock's 20 previous days in the set of selected stocks\footnote{These are the days on which the stock was among the 500 most traded stocks of its month.} which we call the \textit{daily reference} of the stock, the level of this mean volatility, and a flag that indicates a short history (thresholded at 5 active days). Thus, the same intraday pattern has a different meaning for a stock at its normal volatility and for a stock whose volatility is far above its recent level.

\subsection{Data}\label{sec:data}
We use unadjusted one-minute bars of US common stocks from FirstRate Data, including delisted stocks, in regular sessions from June 2001 to November 2026. On the first session of each month, the eligible stocks are ranked by their median daily dollar volume over the previous 63 sessions (corresponding to roughly three months), and the top 500 are selected. This leads to 1,971 tickers and 3.17 million stock-days. We pre-train \fm{} on the data up to December 2023, and we reserve 2024-01 to 2025-06 for validation and 2025-07 to 2026-11 for testing. 
Long minute-level histories contain data-feed gaps, in which a stock appears flat and then jumps. We flag a minute when at least 25\% of a sample of liquid stocks have no trade in it, and we remove every training and evaluation window that touches a flagged minute. We find that, out of 6,412 sessions, only 46 contain flagged minutes. Prices are repaired so that $h\ge\max(o,c)$ and $l\le\min(o,c)$, and isolated price errors are replaced (see \cref{app:data}.

Depending on the length of the input window, and using a window step of $15$ minutes, the pre-training set contains between 41.0M (for $L=120$) and 57.7M (for $L=30$) windows per epoch, i.e., all windows of the stock-days in the training period that fit inside the session together with the following 60 minutes and contain no data-feed gaps.

\subsection{Pre-training Targets and Objective}
\label{sec:targets}
Standard time-series pre-training predicts the next values of a series. For intraday forecasting, however, the quantities of interest are often functionals of the future sequence of prices and volumes, rather than the next bar itself. For each horizon $h\in\mathcal{H}$, we define five path functionals over $(t_0,t_0+h]$:
\begin{equation}
\begin{aligned}
&y_h^{\mathrm{hh}}=\tfrac{\log(\max_{s}h_s/c_{t_0})}{\sigma\sqrt h},\quad\ \
y_h^{\mathrm{ll}}=\tfrac{\log(\min_{s}l_s/c_{t_0})}{\sigma\sqrt h},\\
&y_h^{\mathrm{c}}=\tfrac{\log(c_{t_0+h}/c_{t_0})}{\sigma\sqrt h},\qquad
y_h^{\mathrm{rv}}=\log\tfrac{\max(\mathrm{RMS}_h,10^{-4})}{\sigma},\\ 
&y_h^{\mathrm{vol}}=\log(1+\bar v_{h})-\log(1+\bar v_{\mathcal{W}}),
\end{aligned}
\label{eq:targets}
\end{equation}
where $\bar v_h$ and $\bar v_{\mathcal{W}}$ are the mean volumes per minute over the horizon and over the window and $\mathrm{RMS}_h$ is the root mean square of the $h$ one-minute log returns after $t_0$. These targets describe the range, the end point, the activity and the volatility of the path, and they are clipped as the inputs.

The model predicts the quantiles $\tau \in \{0.1, 0.5, 0.9\}$ of the 20 targets ($5$ path functionals $\times$ $4$ horizons), and is optimized using the pinball loss
\cite{koenker1978quantile} averaged over the 60 outputs:
\begin{equation}
\mathcal{L}_{\mathrm{pre}}=\frac{1}{60}\sum_{h\in\mathcal{H}}\sum_{j=1}^{5}\sum_{\tau}
\rho_\tau\bigg(y_h^{(j)}-\hat y_{h}^{(j,\tau)}\bigg),
\label{eq:pinball}
\end{equation}
where $\rho_\tau(u)=\max(\tau u,(\tau-1)u)$. Quantiles are robust to the heavy tails of intraday returns, and the four horizons force the representation to describe the state of the stock at several time scales.

\subsection{Architecture}\label{sec:model}
\fm{} is an encoder-only Transformer, trained from scratch with a pre-LayerNorm configuration \cite{xiong2020preln}, 8 attention heads, model width 256 and feed-forward width 1,024. Each input minute bar becomes a token through a linear mapping of its features $(7\to256)$ plus a learned position embedding counted back from $t_0$, so that the decision minute has the same embedding for every input window length. Four learned \textit{query tokens} (one per prediction horizon) follow the minute tokens, and a \textit{context token} (a linear map of the four context scalars) closes the sequence. After the encoder and a final LayerNorm, a head shared over the horizons maps each query output to the 15 quantiles of its horizon. Since the query token is the only horizon-specific input of the head, the horizon structure of the forecasts is formed inside the encoder. 

We train and evaluate multiple models with input windows $L\in\{30,60,90,120\}$ minutes and depths $N\in\{3,6,12\}$, with approx. 2.4M, 4.8M and 9.5M parameters, respectively. Each model is trained for 10 epochs with the AdamW optimizer \cite{loshchilov2019adamw}, and batch size 512. We provide the detailed training settings in \cref{app:repro}.

\subsection{Transfer to Downstream Tasks}\label{sec:transfer}
For a downstream task, the four query outputs (1,024 features) are concatenated with the normalization statistics of the window, the decision time, the realized volatility and volume of the last 30 minutes, and the daily reference. We use three ways to transfer \fm{}' representations (see \cref{alg:transfer} in the Appendix):

\noindent
\textit{1) Head:} A linear head is fitted on the task with the encoder frozen (e.g., QLIKE and squared error of the log realized volatility for the volatility task), with a ridge penalty selected on validation windows.

\noindent
\textit{2) Fine-tuning:} The head is first fitted with the encoder frozen and, then, the encoder and the head are trained jointly with one shared learning rate. 

\noindent
\textit{3) Forecast head:} A head that receives the 60 quantile forecasts of the pre-trained head in place of the query outputs. With a frozen encoder, it is fitted in the same way as the linear head.

\section{Experiments}\label{sec:results}
We evaluate \fm{} on two sets of downstream tasks. In each task, a model makes a prediction at decision minutes every 30 minutes from 11:30 to 15:00, given an input window with 120 minutes of history. The \textit{volatility} task predicts the log realized volatility of the next 15, 30 and 60 one-minute returns. We measure its performance using the QLIKE of the 60-minute forecast \cite{patton2011qlike}, an error measure for volatility forecasting that ranks forecasts consistently even though the realized volatility is a noisy measure of the true volatility. The \textit{volume} task predicts the log volume per minute in the four 15-minute periods of the next hour, and we measure its performance using the mean absolute error (MAE) over the four periods. The \textit{rest-of-day} tasks predict the realized volatility and the volume from $t_0$ to the close of the session, i.e., 1 to 4.5 hours ahead, and we measure their performance using QLIKE and MAE, respectively. For all tasks, a lower error means a better performance.

A labeled sample is a decision window together with its realized targets. For a downstream task, the training set contains the samples of 1,000 random training days with 40 stocks per day, leading to about 312,000 samples in total. The test set contains the samples of 200 stocks on each of the 353 full sessions of a 17-month period that follows the pre-training and validation data, leading to about 563,000 samples in total. Hyperparameters and early stopping use 20,000 fixed validation samples.

A pre-trained model of financial markets is useful in practice only when it outperforms what a practitioner would otherwise use, on data that follow its pre-training period. Therefore, all methods are evaluated on the same test samples, with three seeds per method. To compare a method A with a method B on a task, we report the relative improvement of A over B, i.e., $1-\mathrm{err}(A)/\mathrm{err}(B)$, where $\mathrm{err}(\cdot)$ is the error metric used for the task (QLIKE or MAE) on the test samples, with the per-sample errors averaged over the three seeds. For example, a relative improvement of $+2$\% means that the error of A is 2\% lower than that of B, and a positive value means that A is better than B. We also report its 95\% interval from a paired bootstrap over trading days \cite{kunsch1989bootstrap}, i.e., we resample whole trading days and compute the errors of A and B on the same resampled windows, since the errors of different stocks on the same day are correlated.

We first compare \fm{} with the same network architecture trained from scratch and with supervised models. The main inputs of the HAR-type linear models \cite{corsi2009har} are the realized volatility of the last 5, 15, 30, 60 and 120 minutes before $t_0$ and the mean volume of the last 5, 30 and 120 minutes before $t_0$, and these models forecast the targets after $t_0$. One HAR-type model always uses 120 minutes of history, i.e., more history than the models with shorter input windows, and the other uses only the model's input window. The other supervised models are an MLP network, two-layer GRU and LSTM networks on the normalized window, and the DeepLOB \cite{zhang2019deeplob} and TABL \cite{tran2019tabl} networks adapted to one-minute bars, i.e., with the same inputs as the recurrent networks and with regression outputs instead of the three mid-price classes. All methods receive the decision time, the realized volatility and volume of the last 30 minutes, and the daily reference of the stock. The QLIKE term of a window is bounded in the training losses of all methods (see \cref{app:protocol}). The best competing model is selected per task and sample size on the validation windows. We provide more details in \cref{app:baselines}.

\begin{table}[t]
\caption{Test error of all methods (120-minute window, depth 3). Last row: relative improvement (\%) of fine-tuned \fm{} over the best competing model selected on validation. Best in bold, second-best underlined.}\label{tab:methods}
\centering
\footnotesize
\setlength{\tabcolsep}{2.2pt}
\resizebox{\columnwidth}{!}{%
\begin{tabular}{l rrrr}
\toprule
 & \multicolumn{2}{c}{Next 60 minutes} & \multicolumn{2}{c}{Rest of the day} \\
\cmidrule(lr){2-3}\cmidrule(lr){4-5}
Method & Volatility $\downarrow$ & Volume $\downarrow$ & Volatility $\downarrow$ & Volume $\downarrow$ \\
\midrule
HAR linear, 120 min & 0.1450 & 0.3691 & 0.1273 & 0.2576 \\
HAR linear, window & 0.1450 & 0.3691 & 0.1273 & 0.2576 \\
MLP network & 0.1407 & 0.3661 & 0.1198 & 0.2523 \\
GRU network & 0.1354 & 0.3597 & 0.1164 & 0.2486 \\
LSTM network & 0.1362 & 0.3612 & 0.1181 & 0.2473 \\
DeepLOB (adapted) & 0.1377 & 0.3631 & \underline{0.1161} & 0.2525 \\
TABL (adapted) & 0.1378 & 0.3637 & 0.1207 & 0.2517 \\
\midrule
Random encoder, linear head & 0.1434 & 0.3674 & 0.1246 & 0.2547 \\
Scratch (same network) & 0.1356 & 0.3582 & 0.1173 & 0.2496 \\
\midrule
\fm{}, linear head & \underline{0.1333} & \underline{0.3519} & 0.1163 & \underline{0.2450} \\
\fm{}, fine-tuned & \textbf{0.1330} & \textbf{0.3515} & \textbf{0.1148} & \textbf{0.2445} \\
\bottomrule
\end{tabular}
}

\end{table}

\begin{table*}[t]
\caption{Test error of fine-tuned \fm{} and relative improvement (\%) over the same network trained from scratch and over the best supervised baseline selected on validation. Mean over 3 seeds; 95\% paired day-block intervals in brackets.}\label{tab:family}
\centering
\small
\setlength{\tabcolsep}{3.5pt}
\resizebox{0.7\textwidth}{!}{%
\begin{tabular}{l rll rll}
\toprule
 & \multicolumn{3}{c}{Volatility, next 60 min (QLIKE)} & \multicolumn{3}{c}{Volume, next 60 min (MAE)} \\
\cmidrule(lr){2-4}\cmidrule(lr){5-7}
Model & Error $\downarrow$ & vs scratch $\uparrow$ & vs best baseline $\uparrow$ & Error $\downarrow$ & vs scratch $\uparrow$ & vs best baseline $\uparrow$ \\
\midrule
L30\_d3 & 0.1396 & ${+2.8}$ {\scriptsize[$+2.1$, $+3.4$]} & ${+3.7}$ {\scriptsize[$+2.3$, $+5.2$]} & 0.3626 & ${+1.4}$ {\scriptsize[$+1.3$, $+1.4$]} & ${+1.8}$ {\scriptsize[$+1.6$, $+1.9$]} \\
L60\_d3 & 0.1356 & ${+1.9}$ {\scriptsize[$+1.3$, $+2.6$]} & ${+2.5}$ {\scriptsize[$+1.8$, $+3.1$]} & 0.3549 & ${+1.4}$ {\scriptsize[$+1.3$, $+1.5$]} & ${+2.5}$ {\scriptsize[$+2.3$, $+2.6$]} \\
L90\_d3 & 0.1337 & ${+1.6}$ {\scriptsize[$+0.7$, $+2.5$]} & ${+2.2}$ {\scriptsize[$+0.9$, $+3.4$]} & 0.3525 & ${+2.4}$ {\scriptsize[$+2.2$, $+2.5$]} & ${+2.6}$ {\scriptsize[$+2.4$, $+2.7$]} \\
L120\_d3 & 0.1330 & ${+1.9}$ {\scriptsize[$+1.2$, $+2.5$]} & ${+2.4}$ {\scriptsize[$+1.5$, $+3.2$]} & 0.3515 & ${+1.9}$ {\scriptsize[$+1.8$, $+2.0$]} & ${+2.3}$ {\scriptsize[$+2.1$, $+2.4$]} \\
\midrule
L30\_d6 & 0.1399 & ${+3.0}$ {\scriptsize[$+2.5$, $+3.5$]} & ${+3.5}$ {\scriptsize[$+2.2$, $+4.9$]} & 0.3624 & ${+2.2}$ {\scriptsize[$+2.0$, $+2.3$]} & ${+1.8}$ {\scriptsize[$+1.6$, $+2.0$]} \\
L60\_d6 & 0.1358 & ${+1.7}$ {\scriptsize[$+0.7$, $+2.6$]} & ${+2.3}$ {\scriptsize[$+1.3$, $+3.3$]} & 0.3551 & ${+1.5}$ {\scriptsize[$+1.4$, $+1.5$]} & ${+2.4}$ {\scriptsize[$+2.3$, $+2.6$]} \\
L90\_d6 & 0.1341 & ${+2.1}$ {\scriptsize[$+1.4$, $+2.8$]} & ${+1.8}$ {\scriptsize[$+0.6$, $+2.9$]} & 0.3528 & ${+2.4}$ {\scriptsize[$+2.2$, $+2.5$]} & ${+2.5}$ {\scriptsize[$+2.3$, $+2.7$]} \\
L120\_d6 & 0.1328 & ${+1.7}$ {\scriptsize[$+0.9$, $+2.5$]} & ${+2.5}$ {\scriptsize[$+1.6$, $+3.5$]} & 0.3514 & ${+2.0}$ {\scriptsize[$+1.9$, $+2.1$]} & ${+2.3}$ {\scriptsize[$+2.2$, $+2.4$]} \\
\midrule
L30\_d12 & 0.1400 & ${+2.8}$ {\scriptsize[$+2.2$, $+3.4$]} & ${+3.5}$ {\scriptsize[$+2.1$, $+4.9$]} & 0.3626 & ${+2.7}$ {\scriptsize[$+2.6$, $+2.9$]} & ${+1.8}$ {\scriptsize[$+1.6$, $+2.0$]} \\
L60\_d12 & 0.1356 & ${+2.3}$ {\scriptsize[$+1.7$, $+2.9$]} & ${+2.5}$ {\scriptsize[$+1.9$, $+3.1$]} & 0.3557 & ${+2.4}$ {\scriptsize[$+2.3$, $+2.5$]} & ${+2.2}$ {\scriptsize[$+2.1$, $+2.4$]} \\
L90\_d12 & 0.1339 & ${+1.6}$ {\scriptsize[$+0.9$, $+2.3$]} & ${+1.9}$ {\scriptsize[$+1.2$, $+2.6$]} & 0.3529 & ${+1.4}$ {\scriptsize[$+1.3$, $+1.5$]} & ${+2.5}$ {\scriptsize[$+2.3$, $+2.6$]} \\
L120\_d12 & 0.1335 & ${+1.3}$ {\scriptsize[$+0.5$, $+2.2$]} & ${+2.0}$ {\scriptsize[$+1.1$, $+3.0$]} & 0.3520 & ${+1.3}$ {\scriptsize[$+1.2$, $+1.4$]} & ${+2.1}$ {\scriptsize[$+2.0$, $+2.3$]} \\
\bottomrule
\end{tabular}

}
\end{table*}

\begin{table}[t]
\caption{Relative improvement (\%) of the forecast head over the best baseline (selected on validation) on next-hour volatility and volume prediction. Mean over 3 seeds; 95\% paired day-block intervals in brackets.}\label{tab:fprobe}
\centering
\footnotesize
\resizebox{\columnwidth}{!}{%
\begin{tabular}{lllll}
\toprule
 & \multicolumn{2}{c}{10{,}000 samples} & \multicolumn{2}{c}{all samples} \\
\cmidrule(lr){2-3}\cmidrule(lr){4-5}
Model & Volatility & Volume & Volatility & Volume \\
\midrule
L30\_d3 & ${+3.9}$ {\scriptsize[$+2.5$, $+5.2$]} & ${+1.0}$ {\scriptsize[$+0.8$, $+1.2$]} & ${+4.0}$ {\scriptsize[$+2.6$, $+5.3$]} & ${+1.3}$ {\scriptsize[$+1.1$, $+1.5$]} \\
L60\_d3 & ${+7.4}$ {\scriptsize[$+5.7$, $+9.1$]} & ${+3.3}$ {\scriptsize[$+3.1$, $+3.5$]} & ${+3.2}$ {\scriptsize[$+2.4$, $+4.0$]} & ${+2.0}$ {\scriptsize[$+1.9$, $+2.1$]} \\
L90\_d3 & ${+5.5}$ {\scriptsize[$+4.3$, $+6.7$]} & ${+3.7}$ {\scriptsize[$+3.5$, $+3.8$]} & ${+3.4}$ {\scriptsize[$+2.5$, $+4.3$]} & ${+2.3}$ {\scriptsize[$+2.2$, $+2.5$]} \\
L120\_d3 & ${+5.3}$ {\scriptsize[$+3.8$, $+6.7$]} & ${+3.4}$ {\scriptsize[$+3.2$, $+3.5$]} & ${+3.1}$ {\scriptsize[$+2.1$, $+4.1$]} & ${+1.7}$ {\scriptsize[$+1.6$, $+1.8$]} \\
\midrule
L30\_d6 & ${+4.0}$ {\scriptsize[$+2.6$, $+5.5$]} & ${+1.2}$ {\scriptsize[$+1.0$, $+1.4$]} & ${+4.1}$ {\scriptsize[$+2.6$, $+5.5$]} & ${+1.4}$ {\scriptsize[$+1.2$, $+1.6$]} \\
L60\_d6 & ${+7.2}$ {\scriptsize[$+5.5$, $+8.9$]} & ${+3.3}$ {\scriptsize[$+3.1$, $+3.5$]} & ${+3.2}$ {\scriptsize[$+2.4$, $+4.0$]} & ${+2.0}$ {\scriptsize[$+1.9$, $+2.1$]} \\
L90\_d6 & ${+5.2}$ {\scriptsize[$+4.0$, $+6.4$]} & ${+3.6}$ {\scriptsize[$+3.4$, $+3.7$]} & ${+2.8}$ {\scriptsize[$+1.9$, $+3.7$]} & ${+2.2}$ {\scriptsize[$+2.1$, $+2.4$]} \\
L120\_d6 & ${+4.9}$ {\scriptsize[$+3.6$, $+6.1$]} & ${+3.3}$ {\scriptsize[$+3.2$, $+3.5$]} & ${+3.1}$ {\scriptsize[$+2.2$, $+3.9$]} & ${+1.7}$ {\scriptsize[$+1.6$, $+1.8$]} \\
\midrule
L30\_d12 & ${+4.4}$ {\scriptsize[$+3.0$, $+5.8$]} & ${+1.2}$ {\scriptsize[$+1.1$, $+1.4$]} & ${+4.3}$ {\scriptsize[$+2.8$, $+5.7$]} & ${+1.4}$ {\scriptsize[$+1.2$, $+1.6$]} \\
L60\_d12 & ${+7.1}$ {\scriptsize[$+5.5$, $+8.6$]} & ${+3.1}$ {\scriptsize[$+3.0$, $+3.3$]} & ${+3.2}$ {\scriptsize[$+2.5$, $+3.9$]} & ${+1.9}$ {\scriptsize[$+1.8$, $+2.1$]} \\
L90\_d12 & ${+4.7}$ {\scriptsize[$+3.6$, $+5.8$]} & ${+3.4}$ {\scriptsize[$+3.2$, $+3.5$]} & ${+2.5}$ {\scriptsize[$+1.6$, $+3.3$]} & ${+2.1}$ {\scriptsize[$+1.9$, $+2.2$]} \\
L120\_d12 & ${+5.0}$ {\scriptsize[$+3.8$, $+6.3$]} & ${+3.4}$ {\scriptsize[$+3.2$, $+3.5$]} & ${+2.7}$ {\scriptsize[$+1.9$, $+3.6$]} & ${+1.7}$ {\scriptsize[$+1.6$, $+1.8$]} \\
\bottomrule
\end{tabular}

}
\end{table}

\subsection{Comparison with Supervised Models}\label{sec:exp1}
In this experiment, we evaluate whether the pre-trained representations transfer to intraday forecasting. We train all supervised models with the labeled training samples, fine-tune the \fm{} models on the same samples, and compare their performance on the test samples. We report the results of all methods for the \fm{} model ($L=120$, depth 3) in \cref{tab:methods}, and the results of all \fm{} models in \cref{tab:family}.

Fine-tuned \fm{} obtains the best result on all four tasks, and the linear head on the frozen \fm{} is second on all tasks except rest-of-day volatility prediction, where the adapted DeepLOB network is second. Fine-tuned \fm{} outperforms the same network architecture trained from scratch and the best supervised baseline for all twelve models on both next-hour tasks. On next-hour volume prediction, the gains of the 30-minute models over the best baseline are the smallest, probably because they observe a quarter of the history of their best baseline (the 120-minute HAR-type model). The gains of pre-training are not explained by the architecture alone. For the 120-minute model, the network trained from scratch is on par with the best baseline on next-hour volatility prediction and better on volume prediction, whereas fine-tuned \fm{} outperforms both. Fine-tuned \fm{} is better than the adapted TABL network for all twelve models on all four tasks, and than the adapted DeepLOB network on all tasks except rest-of-day volatility prediction, where it is better for three models. The forecast head also outperforms the best baseline on both next-hour tasks for all models as shown in the \cref{tab:fprobe}, while fine-tuning has the lower volume error for all models.

\begin{table*}[t]
\caption{Rest-of-day tasks (beyond the pre-training horizon), i.e., relative improvement (\%) of fine-tuned \fm{} over the same network trained from scratch and over the best baseline (selected on validation). Mean over 3 seeds; 95\% paired day-block intervals in brackets.}\label{tab:rest}
\centering
\footnotesize
\setlength{\tabcolsep}{2pt}
\resizebox{0.9\textwidth}{!}{%
\begin{tabular}{l lll lll}
\toprule
 & \multicolumn{3}{c}{Rest-of-day RV (QLIKE)} & \multicolumn{3}{c}{Rest-of-day volume (MAE)} \\
\cmidrule(lr){2-4}\cmidrule(lr){5-7}
Model & vs from scratch, 10k & vs from scratch, all & vs best, all & vs from scratch, 10k & vs from scratch, all & vs best, all \\
\midrule
L30\_d3 & ${+4.3}$ {\scriptsize[$+1.9$, $+6.8$]} & $+0.7$ {\scriptsize[$0.0$, $+1.4$]} & ${+3.6}$ {\scriptsize[$+1.4$, $+5.9$]} & ${+1.1}$ {\scriptsize[$+0.7$, $+1.4$]} & ${+3.2}$ {\scriptsize[$+2.9$, $+3.6$]} & ${-0.4}$ {\scriptsize[$-0.7$, $-0.1$]} \\
L60\_d3 & ${+3.0}$ {\scriptsize[$+0.3$, $+5.9$]} & ${+2.2}$ {\scriptsize[$+1.3$, $+3.1$]} & ${+2.4}$ {\scriptsize[$+0.5$, $+4.4$]} & ${+3.1}$ {\scriptsize[$+2.8$, $+3.5$]} & ${+1.1}$ {\scriptsize[$+0.7$, $+1.5$]} & $+0.4$ {\scriptsize[$-0.1$, $+0.9$]} \\
L90\_d3 & $+2.9$ {\scriptsize[$0.0$, $+5.8$]} & ${+3.5}$ {\scriptsize[$+2.1$, $+4.9$]} & $+1.2$ {\scriptsize[$-0.3$, $+2.7$]} & ${+1.7}$ {\scriptsize[$+1.3$, $+2.1$]} & ${+0.8}$ {\scriptsize[$+0.3$, $+1.2$]} & ${+1.3}$ {\scriptsize[$+0.8$, $+1.8$]} \\
L120\_d3 & ${+4.3}$ {\scriptsize[$+1.6$, $+7.1$]} & ${+2.1}$ {\scriptsize[$+0.9$, $+3.3$]} & $+1.0$ {\scriptsize[$-0.4$, $+2.5$]} & ${+2.7}$ {\scriptsize[$+2.3$, $+3.0$]} & ${+2.0}$ {\scriptsize[$+1.6$, $+2.4$]} & ${+1.1}$ {\scriptsize[$+0.7$, $+1.6$]} \\
\midrule
L30\_d6 & ${+4.7}$ {\scriptsize[$+1.8$, $+7.7$]} & ${+2.6}$ {\scriptsize[$+1.9$, $+3.2$]} & ${+3.5}$ {\scriptsize[$+1.3$, $+5.9$]} & ${-1.4}$ {\scriptsize[$-1.9$, $-1.0$]} & ${+2.8}$ {\scriptsize[$+2.5$, $+3.0$]} & ${+0.5}$ {\scriptsize[$+0.1$, $+0.8$]} \\
L60\_d6 & $+1.4$ {\scriptsize[$-1.6$, $+4.5$]} & ${+1.8}$ {\scriptsize[$+0.7$, $+2.8$]} & $+1.8$ {\scriptsize[$-0.1$, $+3.8$]} & ${+2.3}$ {\scriptsize[$+2.0$, $+2.6$]} & ${+1.6}$ {\scriptsize[$+1.1$, $+2.0$]} & ${+1.4}$ {\scriptsize[$+0.9$, $+1.9$]} \\
L90\_d6 & ${+3.3}$ {\scriptsize[$+1.0$, $+5.5$]} & ${+2.2}$ {\scriptsize[$+0.7$, $+3.6$]} & $-0.1$ {\scriptsize[$-1.4$, $+1.2$]} & ${+1.9}$ {\scriptsize[$+1.6$, $+2.2$]} & ${+3.6}$ {\scriptsize[$+3.0$, $+4.1$]} & ${+2.0}$ {\scriptsize[$+1.6$, $+2.3$]} \\
L120\_d6 & ${+4.0}$ {\scriptsize[$+1.4$, $+6.5$]} & ${+4.8}$ {\scriptsize[$+3.2$, $+6.4$]} & $+1.1$ {\scriptsize[$-0.1$, $+2.4$]} & ${+3.1}$ {\scriptsize[$+2.7$, $+3.4$]} & ${+3.8}$ {\scriptsize[$+3.4$, $+4.1$]} & ${+1.8}$ {\scriptsize[$+1.4$, $+2.2$]} \\
\midrule
L30\_d12 & ${+5.2}$ {\scriptsize[$+2.2$, $+8.4$]} & ${+2.6}$ {\scriptsize[$+1.2$, $+4.1$]} & ${+4.9}$ {\scriptsize[$+1.9$, $+7.9$]} & ${-3.2}$ {\scriptsize[$-3.8$, $-2.8$]} & ${+1.8}$ {\scriptsize[$+1.3$, $+2.2$]} & ${-1.8}$ {\scriptsize[$-2.2$, $-1.4$]} \\
L60\_d12 & ${+3.1}$ {\scriptsize[$+0.3$, $+6.0$]} & ${+1.8}$ {\scriptsize[$+1.1$, $+2.6$]} & $+1.0$ {\scriptsize[$-0.5$, $+2.4$]} & ${-1.2}$ {\scriptsize[$-1.5$, $-0.8$]} & ${+2.0}$ {\scriptsize[$+1.8$, $+2.2$]} & ${+2.5}$ {\scriptsize[$+2.2$, $+2.8$]} \\
L90\_d12 & $+0.9$ {\scriptsize[$-1.7$, $+3.4$]} & $+1.3$ {\scriptsize[$-0.4$, $+2.9$]} & $+0.8$ {\scriptsize[$-1.3$, $+3.0$]} & ${+2.9}$ {\scriptsize[$+2.6$, $+3.2$]} & ${+3.2}$ {\scriptsize[$+3.0$, $+3.5$]} & ${+2.5}$ {\scriptsize[$+2.2$, $+2.8$]} \\
L120\_d12 & ${+3.9}$ {\scriptsize[$+1.3$, $+6.4$]} & $+1.0$ {\scriptsize[$-0.1$, $+2.0$]} & $-0.6$ {\scriptsize[$-1.8$, $+0.6$]} & ${+2.8}$ {\scriptsize[$+2.4$, $+3.1$]} & ${+1.2}$ {\scriptsize[$+0.7$, $+1.6$]} & ${+1.0}$ {\scriptsize[$+0.6$, $+1.4$]} \\
\bottomrule
\end{tabular}

}
\end{table*}

\subsection{Generalization beyond the Pre-training Horizon}\label{sec:exp3}
The rest-of-day tasks require forecasts up to 4.5 hours ahead, while pre-training covers 60 minutes. In this experiment, we evaluate whether \fm{} models learn a state of the stock that generalizes beyond the horizons that they were trained on. We report the results for the \fm{} model ($L=120$, depth 3) in \cref{tab:methods}, and the results for all models in \cref{tab:rest}. Fine-tuned \fm{} outperforms training from scratch on rest-of-day volume prediction for all models and on rest-of-day volatility prediction for most models. Against the best baseline, it is better on volume prediction for most models, but two 30-minute models are worse, and on volatility prediction it is better for four models and on par for the others. The benefit of pre-training over training from scratch extends beyond the pre-training horizon.

\subsection{Comparison with Time-Series Foundation Models}
\label{sec:tsfm}

\begin{table}[t]
\caption{Next-hour test error of \fm{} ($L=120$, depth 3) and six time-series foundation models (five sessions of context, mean over 3 seeds). Best baseline: selected on validation. Best in bold, second-best underlined.}\label{tab:tsfm}
\centering
\footnotesize
\setlength{\tabcolsep}{2.4pt}
\resizebox{0.95\columnwidth}{!}{%
\resizebox{\columnwidth}{!}{%
\begin{tabular}{lrrrr}
\toprule
 & \multicolumn{2}{c}{10{,}000 samples} & \multicolumn{2}{c}{all samples} \\
\cmidrule(lr){2-3}\cmidrule(lr){4-5}
Method & Vol. & Volume & Vol. & Volume \\
\midrule
HAR linear, 120 min & 0.1463 & 0.3699 & 0.1450 & 0.3691 \\
Best baseline & 0.1407 & 0.3671 & 0.1362 & 0.3597 \\
\midrule
Chronos-Bolt (base), zero-shot & 0.1676 & 0.4806 & 0.1676 & 0.4806 \\
Chronos-Bolt (base), linear head & 0.1448 & 0.3701 & 0.1436 & 0.3685 \\
Chronos-2, zero-shot & 0.1922 & 0.3904 & 0.1922 & 0.3904 \\
Chronos-2, linear head & 0.1406 & \underline{0.3612} & 0.1394 & 0.3600 \\
TimesFM 2.5, zero-shot & 0.1438 & 0.4308 & 0.1438 & 0.4308 \\
TimesFM 2.5, linear head & 0.1406 & 0.3636 & 0.1392 & 0.3617 \\
TimesFM 3.0, zero-shot & 0.1457 & 0.4068 & 0.1457 & 0.4068 \\
TimesFM 3.0, linear head & 0.1398 & 0.3614 & 0.1378 & 0.3597 \\
Kronos-small, zero-shot & 0.8515 & 0.4351 & 0.8515 & 0.4351 \\
Kronos-small, linear head & 0.1553 & 0.3691 & 0.1534 & 0.3681 \\
Kronos-base, zero-shot & 0.8774 & 0.4388 & 0.8774 & 0.4388 \\
Kronos-base, linear head & 0.1552 & 0.3697 & 0.1534 & 0.3687 \\
\midrule
\fm{}, forecast head & \textbf{0.1333} & \textbf{0.3548} & \textbf{0.1320} & \underline{0.3535} \\
\fm{}, fine-tuned & \underline{0.1379} & 0.3649 & \underline{0.1330} & \textbf{0.3515} \\
\bottomrule
\end{tabular}
}

}
\end{table}

Pre-trained time-series foundation models forecast a series without training on it, which makes them a natural reference for a pre-trained model of market data. In this experiment, we compare \fm{} with four recent models of this type, i.e., Chronos-Bolt (base) and Chronos-2 \cite{ansari2024chronos,ansari2025chronos2}, and TimesFM 2.5 and 3.0 \cite{das2024timesfm}, and with Kronos-small and Kronos-base \cite{shi2026kronos} which are pre-trained on candlesticks. Since the first four models are univariate, each decision window gives two series of 5-minute blocks, i.e., the mean squared one-minute return and the mean volume per minute. Kronos receives the same blocks as 5-minute candlesticks, i.e., the open, high, low and close prices, the volume and an approximation of the traded value of each block, together with its start time (see \cref{app:tsfm}). It samples one path up to the close, and we compute the same two series from this path. The models receive either the last 120 minutes, as the HAR-type baseline, or the session up to $t_0$ after the previous five sessions of the stock, and they forecast the deciles of every block up to the close (for Kronos, all deciles are the sampled path). 
We use these forecasts in two ways. The \textit{zero-shot} forecast of a target is computed from the mean of the deciles. The \textit{linear head} is fitted on 36 features of the forecasts and on the inputs that all methods receive, i.e., the decision time, the realized volatility and volume of the last 30 minutes, and the daily reference of the stock. It is trained in the same way as the linear head of \fm{}. All trained methods use either all training samples or a random subset of 10,000 of them. We provide the details in \cref{app:tsfm}.

Zero-shot forecasts require multi-day context. With the 120 minutes of the HAR-type model, the zero-shot forecasts of all six models are worse on next-hour volatility and volume prediction (\cref{tab:tsfm_full} in Appendix) than the HAR-type model. This is probably because a two-hour window does not show the intraday pattern. With five sessions, the next-hour volatility errors of zero-shot TimesFM 2.5 and 3.0 are on par with those of the HAR-type model, and with those of the best baseline only with 10,000 samples. The zero-shot forecasts of Chronos-Bolt and Chronos-2 remain behind the HAR-type model on volatility prediction. On volume prediction, no zero-shot method reaches the HAR-type model, even with five sessions, and the closest is Chronos-2. Kronos is in the range of the other models on volume prediction, but far behind them on volatility prediction, and its heads are also behind the HAR-type model on next-hour volatility prediction. In \cref{app:tsfm}, we show that a recalibration of its zero-shot volatility forecasts removes most of their gap to the HAR-type model.

With all training samples, fine-tuned \fm{} outperforms all zero-shot forecasts and heads on all tasks, with two exceptions on the rest-of-day tasks: it is on par with the heads on Chronos-2 and TimesFM with five sessions on volatility prediction, and the head on Chronos-2 with five sessions is better than \fm{} on volume prediction. With 10,000 training samples, fine-tuned \fm{} and the forecast head outperform all zero-shot forecasts and heads on next-hour volatility prediction. On the other tasks, the heads on Chronos-2 and TimesFM with five sessions outperform fine-tuned \fm{} in most cases, while the forecast head is better than or on par with them, except the head on Chronos-2 on rest-of-day volume prediction.

These results show that TimesFM with multi-day context is a strong forecaster of intraday volatility, unlike the candlestick paths sampled by Kronos, and that the heads on the five-session forecasts of Chronos-2 and TimesFM are strong with few samples and on the rest-of-day tasks. The advantage of \fm{} is clearest on the next-hour tasks. Here we highlight that, with five sessions, the foundation models see more history than \fm{}, whose window covers at most 120 minutes and four daily context scalars.

\begin{table}[t]
\caption{Ablation of the pre-training objective (60- and 120-minute windows): difference of model A and model B (percentage points) in the relative improvement of the pinball loss over constant quantiles, on the 16 targets that all models predict. 95\% paired day-block intervals in brackets. (a) Realized-volatility targets and context token, (b) dropout and decision-minute shifts, (c) no masked reconstruction.}\label{tab:ablation}
\centering
\footnotesize
\setlength{\tabcolsep}{3pt}
\resizebox{\columnwidth}{!}{%
\begin{tabular}{@{}lll@{}}
\toprule
Comparison (A vs B) & $L=60$ & $L=120$ \\
\midrule
(a) vs reference & ${+0.594}$ {\scriptsize[$+0.538$, $+0.654$]} & ${+0.366}$ {\scriptsize[$+0.315$, $+0.424$]} \\
(b) vs reference & $-0.016$ {\scriptsize[$-0.046$, $+0.013$]} & ${-0.124}$ {\scriptsize[$-0.162$, $-0.083$]} \\
(c) vs reference & ${-0.071}$ {\scriptsize[$-0.101$, $-0.039$]} & ${-0.043}$ {\scriptsize[$-0.075$, $-0.008$]} \\
(a)+(b)+(c) vs (a) & ${+0.093}$ {\scriptsize[$+0.049$, $+0.135$]} & $+0.048$ {\scriptsize[$-0.006$, $+0.099$]} \\
\bottomrule
\end{tabular}
}

\end{table}

\subsection{Design Analysis}\label{sec:exp4}
\textit{1) Pre-training objective:}\label{sec:ablations}
We analyze the pre-training objective with a variable-length model (input windows of 15 to 120 minutes, 3 layers, 10 epochs). The reference model predicts the quantiles of four path functionals, i.e., all except the realized volatility, has no context token, dropout or decision-minute shifts, and also learns to reconstruct masked input minutes. We then (a) add the realized-volatility targets and the context token, (b) add dropout and decision-minute shifts, and (c) remove the masked reconstruction loss. We report the results for input windows of 60 and 120 minutes in \cref{tab:ablation}, and for all input windows in \cref{tab:ablation_full} of the Appendix. Change (a) increases the relative improvement of the pinball loss over constant quantiles for every input window, and most for short windows, which lack the stock's normal level. Alone, changes (b) and (c) have small effects in both directions. Together with (a), changes (b) and (c) further increase the relative improvement, for windows of 15 to 60 minutes. Therefore, \fm{} uses all three changes.

\noindent
\textit{2) Window length versus depth:} The error decreases with the input window length for every depth (see \cref{fig:teaser}). At depth 3, a 120-minute window outperforms a 30-minute window on volatility and volume prediction, and the gain from 90 to 120 minutes remains significant on volume prediction, but not on volatility prediction (see \cref{tab:compare}). Depth does not lead to consistent improvements, i.e., models with 6 or 12 layers stay close to the 3-layer models on both next-hour tasks, and on these tasks most of the significant differences favor the 3-layer models (see \cref{tab:compare}, and \cref{tab:compare_full} in the Appendix).

\begin{table}[t]
\caption{Relative improvement (\%) of model A over model B (fine-tuned). sup.: the same network trained on downstream-type targets at the pre-training scale. 95\% paired day-block intervals in brackets.}\label{tab:compare}
\centering
\footnotesize
\setlength{\tabcolsep}{2.5pt}
\resizebox{0.9\columnwidth}{!}{%
\resizebox{\columnwidth}{!}{%
\begin{tabular}{lrr}
\toprule
Comparison (A vs B) & Volatility & Volume \\
\midrule
L120 vs L30 (d3) & ${+4.8}$ {\scriptsize[$+4.0$, $+5.5$]} & ${+3.1}$ {\scriptsize[$+2.9$, $+3.2$]} \\
L120 vs L60 (d3) & ${+1.9}$ {\scriptsize[$+1.5$, $+2.4$]} & ${+1.0}$ {\scriptsize[$+0.9$, $+1.0$]} \\
L120 vs L90 (d3) & $+0.5$ {\scriptsize[$-0.2$, $+1.1$]} & ${+0.3}$ {\scriptsize[$+0.2$, $+0.3$]} \\
\midrule
d6 vs d3 (L60) & $-0.2$ {\scriptsize[$-0.7$, $+0.4$]} & ${0.0}$ {\scriptsize[$-0.1$, $0.0$]} \\
d12 vs d3 (L60) & $0.0$ {\scriptsize[$-0.3$, $+0.3$]} & ${-0.2}$ {\scriptsize[$-0.3$, $-0.2$]} \\
d6 vs d3 (L120) & $+0.2$ {\scriptsize[$-0.1$, $+0.5$]} & $0.0$ {\scriptsize[$0.0$, $+0.1$]} \\
d12 vs d3 (L120) & $-0.3$ {\scriptsize[$-0.7$, $0.0$]} & ${-0.1}$ {\scriptsize[$-0.2$, $-0.1$]} \\
\midrule
\fm{} vs sup.\ (L60) & $-0.2$ {\scriptsize[$-0.6$, $+0.1$]} & ${+0.1}$ {\scriptsize[$+0.1$, $+0.2$]} \\
\fm{} vs sup.\ (L120) & ${+0.6}$ {\scriptsize[$+0.3$, $+0.8$]} & $0.0$ {\scriptsize[$-0.1$, $+0.1$]} \\
\bottomrule
\end{tabular}
}

}
\end{table}

\noindent
\textit{3) Pre-training versus supervised training at scale:} To verify that the gains do not arise only from the amount of data, we train the same network on the same pre-training samples with downstream-type targets, i.e., the log realized volatility and the log volume ratio at the four horizons with the mean squared error. We then fine-tune both models using the same protocol. After fine-tuning, \fm{} is on par with or better than the supervised network on volatility prediction, while the differences on volume prediction are small and in both directions (see \cref{tab:compare}, and \cref{tab:compare_full} in the Appendix). With frozen features (linear head), the two networks are on par on both next-hour tasks for both windows. Thus, supervised training at the pre-training scale reaches most of the next-hour gains of \fm{}, but it needs targets of the downstream task type. In contrast, the objective of \fm{} learns representations that are competitive, and sometimes superior, after fine-tuning without prior specification of the downstream task. This supports its use as a strong foundation model.

\section{Conclusion}\label{sec:conclusion}
In this paper, we introduced \fm{}, a pre-trained foundation model for one-minute stock bars that learns quantiles of path functionals at four horizons from scale-free windows and a daily context token. This leads to a Transformer encoder that serves nearly 2,000 stocks without stock-specific calibration. Over a chronologically held-out 17-month test period, fine-tuned \fm{} outperforms training from scratch, supervised models and six time-series foundation models on next-hour forecasts, and has the lowest error among the supervised models on rest-of-day forecasts. These results make \fm{} a strong model for intraday forecasting with one-minute bars, the most widely available market data.

\section*{Broader impact statement}
This paper presents work whose goal is to advance the field of Machine Learning, applied to intraday forecasting in equity markets. Intraday volatility and volume forecasts are inputs to several market functions. In liquidity provision, market makers use volatility forecasts to set quotes and manage inventory risk, which can support tighter bid-ask spreads, greater market depth and more efficient price discovery. In trade execution, volume forecasts are used to schedule large orders over the session, e.g., in volume-weighted average price or participation-rate algorithms, which reduces market impact and implementation shortfall and limits the price pressure of large orders. Exchanges, regulators and policy makers could use such forecasts to monitor market quality and liquidity conditions, and to assess volatility-based safeguards such as circuit breakers and trading halts. The same forecasts can also be inputs to proprietary trading strategies. The main risks are model risk and crowding. Forecast errors tend to be largest on market-wide stress days, when liquidity is scarce, and if many participants rely on similar models, their quoting and execution decisions could become correlated and amplify liquidity withdrawal and price dislocations. Such models should therefore be subject to independent validation, ongoing monitoring and human oversight, and should not be the sole basis of trading or risk decisions.

The algorithms, code, data, and models provided are strictly for academic and research purposes. They do not constitute investment, financial advice, or trading recommendations. Our evaluation uses historical data of liquid US stocks in regular trading hours and measures forecast errors only. It does not reflect actual market liquidity, slippage, or live trading risks.


\section*{AI use statement}
In this work, generative AI tools were used to create and edit code, and as an additional way to find related work. All AI-assisted work was reviewed and edited as needed and the author takes full responsibility for the content of the paper.

\appendices

\setcounter{table}{0}
\renewcommand{\thetable}{A\arabic{table}}
\def\theHtable{A\arabic{table}}
\setcounter{algorithm}{0}
\renewcommand{\thealgorithm}{A\arabic{algorithm}}
\def\theHalgorithm{A\arabic{algorithm}}
\setcounter{figure}{0}
\renewcommand{\thefigure}{A\arabic{figure}}
\def\theHfigure{A\arabic{figure}}
\crefalias{section}{appendix}
\crefalias{subsection}{subappendix}


\section{Extended Related Work and Background}\label{app:related}
Here we introduce the market-data concepts used in this paper for a general machine learning audience, and we describe other relevant related work.

\subsection{One-Minute Bars and Intraday Forecasting}
A \textit{bar} summarizes the trades of one stock in one minute by its \textit{open}, \textit{high}, \textit{low} and \textit{close} prices and its traded \textit{volume}. Bars of longer intervals, e.g., 5 minutes, are defined in the same way, and a bar is also called a \textit{candlestick}, after the way it is drawn in price charts. US stocks trade in a \textit{regular session} from 09:30 to 16:00 New York time, i.e., 390 one-minute bars per full day. The \textit{realized volatility} of a period is measured from the one-minute log returns $r_t=\log c_t-\log c_{t-1}$, and volatility forecasts are commonly scored by \textit{QLIKE}, an error measure that ranks variance forecasts consistently when the volatility proxy is noisy \cite{patton2011qlike}. Volume forecasts are needed to schedule the execution of large orders over the day, and a stock's \textit{liquidity} is commonly measured by its traded dollar volume.

\subsection{Stylized Facts of Intraday Returns}
Intraday returns exhibit universal and persistent statistical properties known as \textit{stylized facts} \cite{cont2001stylized}, which a model of one-minute bars needs to accommodate:
\begin{itemize}
\item \textit{Heavy-tailed returns}: The distribution of returns is leptokurtic, so that extreme moves occur far more often than under a Gaussian distribution. This motivates quantile targets and clipping instead of a Gaussian likelihood.
\item \textit{Volatility clustering}: Periods of high volatility tend to be followed by high volatility. This makes recent volatility, relative to the stock's normal level, an important input.
\item \textit{Lack of autocorrelation in returns}: The direction of returns is hard to predict, whereas their magnitude and the traded volume are more predictable. Our downstream tasks therefore target volatility and volume prediction.
\item \textit{Intraday seasonality and market-wide shocks}: Volatility and volume follow a strong intraday pattern and react to market-wide events that affect many stocks at the same time.
\end{itemize}

\subsection{Foundation Models for Structured Data}
This work draws inspiration from the success of foundation models beyond natural language, in domains with structured sequential data. For general-purpose time-series forecasting, large pre-trained models have demonstrated strong zero-shot performance on unseen series \cite{das2024timesfm,ansari2024chronos,ansari2025chronos2,woo2024moirai}. In finance, order book messages and trade events have been modeled as a structured ``language'' of market events \cite{nagy2023lobs5,li2025mars,linna2025lobert,kawawa2026tradefm}, and Kronos \cite{shi2026kronos} models candlesticks of different markets and frequencies in the same way, namely it tokenizes them and generates them autoregressively. \fm{} applies the pre-training and fine-tuning paradigm to one-minute bars, the most widely available market data. It is an encoder that is fine-tuned for downstream forecasting tasks, not a generator of bars.

\subsection{Transformers for One-Minute Bars}
Modeling one-minute bars has several challenges, that is, i) the \textit{heterogeneity of scale} across thousands of stocks and 25 years, where price levels, volatility, and volume differ by orders of magnitude, ii) the \textit{heavy tails and market-wide shocks} of intraday returns, the \textit{path nature of the targets}, since the quantities of interest are functionals of the price path within the next hour rather than the next bar, and iii) the \textit{data quality} of long minute-level histories, which contain data-feed gaps. The Transformer encoder architecture has several ingredients for addressing these challenges:
\begin{itemize}
\item \textit{Self-attention}: Attention relates every minute of the window to every other minute and to the context, which suits volatility clustering and intraday patterns within the window.
\item \textit{Query tokens}: Learned query tokens collect, for each horizon, the information that the forecasts of that horizon require, and their outputs form a compact representation for downstream tasks.
\item \textit{Context as a token}: The daily context enters as one more token, so that attention can combine the scale-free window with the stock's normal state.
\end{itemize}

\section{Scale Invariance of the Window Representation}
\label{app:proof}
Here we show why the window representation does not depend on the price level and the volatility scale of a stock, and we give an example of the construction of the features and targets.

\subsection{Why the Features Do Not Depend on the Price Level and the Volatility Scale}
Consider two changes to the prices of a stock-day. The first change multiplies all prices by a constant $a>0$, i.e., every open, high, low and close $p$ becomes $ap$. The second change multiplies all log returns by a constant $k>0$, i.e., every price $p$ becomes $C\,(p/C)^k$ for a fixed price $C>0$, so that the log ratio of any two prices is multiplied by $k$.

\vspace{0.2cm}\noindent
\textit{Price level.} The first change does not change any ratio of two prices, i.e., $\log\frac{ap}{ac_{t_0}}=\log\frac{p}{c_{t_0}}$ and $\log\frac{ac_t}{ac_{t-1}}=r_t$. Therefore, the one-minute log returns, the window volatility $\sigma$ and all price features stay the same.

\vspace{0.2cm}\noindent
\textit{Volatility scale.} With the second change, every $\log(p/c_{t_0})$ becomes $k\log(p/c_{t_0})$, every $r_t$ becomes $kr_t$, and $\sigma$ becomes $k\sigma$. The factor $k$ cancels in every price feature $\frac{k\log(p/c_{t_0})}{k\sigma}=\frac{\log(p/c_{t_0})}{\sigma}$.
The price targets of Eq.~\eqref{eq:targets} are built in the same way, i.e., as log prices relative to $c_{t_0}$ divided by $\sigma\sqrt{h}$, or as the log of the realized volatility relative to $\sigma$, so $k$ cancels in them too. Both changes keep the order of the prices, so the highest high and the lowest low of the horizon are found at the same minutes. The only exception is a very calm window, in which $\sigma$ or the realized volatility of the horizon is at the floor $10^{-4}$, since the floor is not multiplied by $k$.

\vspace{0.2cm}\noindent
\textit{Volume.} The volume feature and the volume target change only slightly when all volumes are multiplied by a constant $b>0$. For large volumes, $\log(1+bv)\approx\log b+\log v$, and the constant $\log b$ cancels in the standardization over the window and in the difference that defines $y_h^{\mathrm{vol}}$. Minutes without trades are the exception, since $\log(1+0)=0$ does not change. The traded flag and the session position do not change.

\vspace{0.2cm}\noindent
The context scalars $\kappa$ do not have these properties, by design they give the scale of the stock that the features remove to the model.

\subsection{Feature Construction Example}
Consider an imaginary stock XYZ with a decision minute $t_0=$ 13:00, a last close $c_{t_0}=\$50.00$ and a window volatility $\sigma=0.0010$ (10\,bp per minute). For the minute $t=$ 12:58 with $o=\$49.95$, $h=\$50.02$, $l=\$49.90$, $c=\$49.97$ and $v=1{,}200$ shares, and a window with $\mu_v=6.5$ and $s_v=0.8$, the features are:
\begin{itemize}
\item $\log(o/c_{t_0})/\sigma=\log(49.95/50.00)/0.001=-1.00$, $\log(h/c_{t_0})/\sigma=0.40$, $\log(l/c_{t_0})/\sigma=-2.00$, $\log(c/c_{t_0})/\sigma=-0.60$,
\item $\tilde v_t=(\log(1{,}201)-6.5)/0.8=(7.09-6.5)/0.8=0.74$,
\item traded flag $=1$ and session clock $\tau_t=208/390=0.53$ (208 minutes after the open).
\end{itemize}
If all prices of XYZ were twice as high, every feature would be unchanged. If the highest high of the next 60 minutes is \$50.30, the realized volatility of these minutes is 0.0012 and the mean volume per minute is 1,500 against 1,000 in the window, the targets of horizon 60 are $y_{60}^{\mathrm{hh}}=\log(50.30/50.00)/(0.001\sqrt{60})=+0.77$, $y_{60}^{\mathrm{rv}}=\log(0.0012/0.001)=+0.18$ and $y_{60}^{\mathrm{vol}}=\log(1{,}501)-\log(1{,}001)=+0.41$.

\section{Reproducibility Notes}\label{app:repro}
Here we provide the configuration of the model, the training settings, the transfer protocol, and the baselines.

\subsection{Model Backbone}
\fm{} is an encoder-only Transformer, trained from scratch with the following configuration:
\begin{itemize}
\item \textbf{Pre-LayerNorm encoder layers} with GELU activations and dropout 0.1, followed by a final LayerNorm.
\item \textbf{Learned position embeddings} counted back from the decision minute, so that $t_0$ has the same embedding for every input length.
\item \textbf{Query and context tokens}: four learned query tokens and one context token (a linear map of the four context scalars plus a learned embedding) after the minute tokens.
\item \textbf{Shared prediction head}: one linear map from each query output to the 15 quantiles of its horizon.
\end{itemize}

\subsection{Model Hyperparameters and Training Configuration}\label{app:hparams}

\begin{itemize}
\item \textbf{Input windows}: 30, 60, 90, 120 minutes
\item \textbf{Encoder layers}: 3, 6, 12
\item \textbf{Embedding dimension}: 256
\item \textbf{Intermediate MLP size}: 1,024
\item \textbf{Attention heads}: 8
\item \textbf{Total parameters}: approx. $2.4$M, $4.8$M and $9.5$M for 3, 6 and 12 layers, respectively
\item \textbf{Optimizer}: AdamW, learning rate $3\cdot10^{-4}$, $\beta=(0.9,0.95)$, weight decay 0.05, gradient clipping 1.0, batch size 512, 2,000 warm-up steps, cosine decay to 5\%, 10 epochs, fp16 mixed precision
\item \textbf{Model selection}: best checkpoint on 16,384 validation windows, evaluated every 2,000 steps
\end{itemize}
Each model is trained on one NVIDIA V100 GPU. \cref{alg:window} describes the construction of a window.

\begin{algorithm}[!htbp]
\caption{Scale-free window construction}
\label{alg:window}
\begin{algorithmic}[1]
\REQUIRE Bars $(o_t,h_t,l_t,c_t,v_t)$ of a stock-day, decision minute $t_0$, window length $L$, context scalars $\kappa$
\STATE $\mathcal{W}\leftarrow\{t_0-L+1,\dots,t_0\}$
\STATE $r_t\leftarrow\log c_t-\log c_{t-1}$ for consecutive minutes in $\mathcal{W}$
\STATE $\sigma\leftarrow\max(\mathrm{std}(r),10^{-4})$ \COMMENT{population standard deviation}
\STATE $\mu_v,s_v\leftarrow$ mean and standard deviation of $\log(1+v_t)$ over $\mathcal{W}$ ($s_v$ floored at 0.25)
\FOR{$t\in\mathcal{W}$}
\STATE $x_t\leftarrow\big(\begin{aligned}[t]&\tfrac{\log(o_t/c_{t_0})}{\sigma},\tfrac{\log(h_t/c_{t_0})}{\sigma},\tfrac{\log(l_t/c_{t_0})}{\sigma},
\tfrac{\log(c_t/c_{t_0})}{\sigma},\\&\tfrac{\log(1+v_t)-\mu_v}{s_v},\mathbb{I}[v_t>0],\tau_t\big)\end{aligned}$
\STATE $x_t\leftarrow\mathrm{clip}(x_t,-50,50)$
\ENDFOR
\RETURN $(x_t)_{t\in\mathcal{W}}$, $\kappa$
\end{algorithmic}
\end{algorithm}

\subsection{Transfer Protocol}
\Cref{alg:transfer} summarizes the transfer of a \fm{} model to a downstream task. The linear heads are fitted with L-BFGS \cite{liu1989lbfgs}, a quasi-Newton optimization method that approximates the curvature of the loss from the gradients of the last iterations. We use all training samples in each iteration (full batch), at most 200 iterations, the last 20 iterations for the curvature and a strong Wolfe line search.

\begin{algorithm}[!htbp]
\caption{Transfer of \fm{} to a downstream task}
\label{alg:transfer}
\begin{algorithmic}[1]
\REQUIRE Pre-trained encoder $f_\theta$, training samples (sample size $n$), 20,000 validation samples, seed $s$
\STATE $\phi\leftarrow[z_5;z_{15};z_{30};z_{60};$ statistics; decision time; last 30 minutes;
daily reference$]$ from $f_\theta$ (encoder frozen). \\
The forecast head uses the 60 pre-trained forecasts in place of $z_5,\dots,z_{60}$
\FOR{$\lambda\in\{10^{-6},10^{-4},10^{-2},0.1,1,10\}$}
\STATE Fit a linear head on all target groups of the task by L-BFGS (full batch) with ridge penalty $\lambda$
\ENDFOR
\STATE Select $\lambda$ on the validation samples
\FOR{$\eta\in\{10^{-5},3\cdot10^{-5},10^{-4}\}$ (selected with seed 0, reused for seeds 1 and 2)}
\STATE Train encoder and head jointly starting from the selected linear head with learning rate $\eta$, and encoder dropout disabled
\STATE Early stopping on the validation samples (at most 40 checks, patience 5)
\ENDFOR
\RETURN The fine-tuned model with the lowest validation loss
\end{algorithmic}
\end{algorithm}

\subsection{Baselines}\label{app:baselines}
We use the following baselines:
\begin{enumerate}
\item \textit{HAR-type linear models}: Linear heads on the realized volatility over the last 5, 15, 30, 60 and 120 minutes, the mean volume over the last 5, 30 and 120 minutes, the 30-minute reversal, the return since the session open and the range of the last 120 minutes, together with a one-hot decision time, the realized volatility and volume of the last 30 minutes and the daily reference. The same-window variant uses only the model's $L$ minutes and no return since the open.

\item \textit{MLP, GRU and LSTM} networks: An MLP with 2 hidden layers (256 or 1,024 units, dropout 0.1), and GRU and LSTM networks with 2 layers of 128 units each, on the normalized window and the same scalars. For the GRU and LSTM networks, the last hidden state of the top layer and the standardized scalars enter a linear output layer. The GRU and LSTM networks have the same learning-rate grid $\{3\cdot10^{-4},10^{-3},3\cdot10^{-3}\}$.

\item \textit{DeepLOB (adapted)}: The network of \cite{zhang2019deeplob}, i.e., three convolutional blocks, an Inception module and an LSTM with 64 units, with Leaky ReLU activations (slope 0.01), 16 filters in the convolutional blocks and 32 in the Inception module. In the original network, the first convolution of each block combines the price and volume, the bid and ask, and the ten levels of the limit order book, and it is followed by two $4\times1$ convolutions over time. Since our data have no order book, the first convolution of the first block combines the seven values of a minute ($1\times7$), and the first convolution of the other two blocks is $1\times1$. The last LSTM state and the standardized scalars of the other methods enter a linear output layer.

\item \textit{TABL (adapted)}: The C(TABL) network of \cite{tran2019tabl}, i.e., two bilinear layers and a temporal attention-augmented bilinear output layer. The original network maps $40\times10$ order-book inputs to $60\times10$, $120\times5$ and $3\times1$. Here, it maps the $7\times L$ window to $60\times L$, $120\times L/2$ and one output per target, with ReLU activations and dropout 0.1 after the hidden layers, and a linear map of the standardized scalars added to the output. As in the original work, it is trained without weight decay and with a max-norm constraint of 5.0 on the incoming weights.

\item \textit{Trained from scratch}: The same network trained from a random initialization, with its own linear head fitted first, encoder dropout 0.1 and learning rate $\{10^{-4},3\cdot10^{-4},10^{-3}\}$.

\item \textit{Random encoder}: A trained linear head receiving input from a randomly initialized encoder.
\end{enumerate}
All networks are trained with batch size 256, AdamW (weight decay 0.05, except TABL), 5\% warm-up and cosine decay to 5\%, for at most 20 epochs and at least 1,000 steps. The learning rates of the networks (and the MLP width) are selected with seed 0 and reused for seeds 1 and 2, while ridge penalties are selected in every run. All networks and linear heads are trained with the losses of the task, with the bounded QLIKE term of \cref{app:protocol}. The adapted DeepLOB and TABL networks receive the inputs of the MLP and the recurrent networks, predict the regression targets of the task with its losses instead of the three mid-price classes, and are trained with the protocol of the other networks (learning rate in $\{3\cdot10^{-4},10^{-3},3\cdot10^{-3}\}$, selected with seed 0), not with the optimizers, learning-rate schedules and batch sizes of the original papers.

\section{Dataset Details and Downstream Protocol}\label{app:dataset}
Here we describe the data set, the cleaning rules, the downstream tasks and the evaluation protocol.

\subsection{Dataset Details}\label{app:data}
The data are one-minute OHLCV (open, high, low and close prices, and volume) bars of US-listed stocks from FirstRate Data (US Stocks, Intraday and End-of-Day OHLCV), regular session (early closes were obtained from the exchange calendar), from June 2001 to November 2026. We use the unadjusted bars, i.e., the traded prices and share volumes, and include the files of delisted stocks, so that the market data of each month contains the stocks that were traded at that time. The window representation and the targets use the bars of one session and do not depend on the price level, so they need no adjustment. Where earlier sessions are used, i.e., in the daily reference and in the five-session context of the time-series foundation models, their volumes and prices are put into the units of the current session with split factors, which we compute from the unadjusted and the split-adjusted daily bars of the same dataset. We do not adjust for dividends. A stock-day is eligible when its previous session had at least 100 traded minutes and a median price of at least \$5. Exchange-traded products are excluded with a public product list, a ticker-reuse rule, hand-made lists and the company names in the ticker list of the dataset, while warrants, rights, units, preferred shares and notes are excluded by symbol and name. Two spellings of one symbol (e.g., with and without a dot) count as one stock. The ticker-reuse rule uses whether a symbol has data in later months. This is information from the future, which is used only to exclude products. The data of a company that changed its ticker can appear under both the old and the new symbol. Therefore, among the candidates of each month, two symbols count as one stock when their last close and median close (within 0.05\%) and their volume (within 25\%) agree on at least 90\% of their common days in the ranking window (at least five days), and we keep only one of them. To reduce the size of the converted data, stock-days with a regular-session dollar volume below about 2.3 million US dollars are not converted. This threshold is below the median dollar volume of the 500th stock of every month, so it does not change the selected stocks. 

\vspace{0.2cm}\noindent
\textit{Cleaning.} We remove rows with non-positive prices or zero volume, merge duplicate (ticker, minute) rows (first open, maximum high, minimum low, last close, summed volume) and repair high and low so that $h\ge\max(o,c)$ and $l\le\min(o,c)$. A price that is more than 20\% and more than 4 ticks away from the median close of the 5 traded minutes before and after it is replaced. 
A minute without a trade gets $o=h=l=c$ equal to the last close and volume 0. 

\vspace{0.2cm}\noindent
\textit{Data-feed gaps.} Each day, up to 100 liquid stocks are sampled: stocks whose median number of traded minutes over their previous five full sessions (at least three) is 385 or more. A minute is flagged when at least 25\% of the sampled stocks have zero volume in it (days with fewer than 20 sampled stocks are not flagged). 46 of 6,412 sessions have flagged minutes.

\subsection{Downstream Protocol and Sensitivity to Extreme Days}\label{app:protocol}
Decision minutes are 11:30, 12:00, \dots, 15:00 on full sessions (eight per day). The sets of 10,000 training samples are random subsets of the training set (one subset per seed). For each method and seed, we store per-day sums of the per-window errors, the relative improvement of A over B is $1-\sum\mathrm{err}(A)/\sum\mathrm{err}(B)$ over the same windows, with the errors averaged over the seeds that both methods have, and the 95\% interval is obtained from 1,000 bootstrap resamples of trading days. 

\vspace{0.2cm}\noindent
\textit{Bounded QLIKE term in training.} For the log realized volatility $y$ of a window and its forecast $f$, the QLIKE term is $e^{u}-u-1$ with $u=2(y-f)$. In all training losses of the transfer study, i.e., of the linear heads, fine-tuning, the networks trained from scratch, the baselines and the heads on the forecasts of the time-series foundation models, and in the early-stopping loss, $u$ is capped at 3. Thus, a window whose realized volatility is more than $e^{1.5}\approx4.5$ times its forecast adds a constant to the loss and does not change the gradient. The test errors use QLIKE without this bound.

\section{Extended Transfer Results}\label{app:tables}
Here we report all paired comparisons between pre-trained models (\cref{tab:compare_full}), and the pre-training ablations for all input lengths (\cref{tab:ablation_full}).

\begin{table*}
\centering
\small
\caption{All paired comparisons between pre-trained models (fine-tuned, point estimates in \%).}
\label{tab:compare_full}
\begin{tabular}{l rrrr}
\toprule
Comparison (A vs B), fine-tuned, all samples & Volatility & Volume & Rest volatility & Rest volume \\
\midrule
window: L120 vs L30 (depth 3) & ${+4.8}$ & ${+3.1}$ & ${+6.4}$ & ${+5.4}$ \\
window: L120 vs L60 (depth 3) & ${+1.9}$ & ${+1.0}$ & ${+2.1}$ & ${+3.5}$ \\
window: L120 vs L90 (depth 3) & $+0.5$ & ${+0.3}$ & ${+1.0}$ & ${+1.5}$ \\
window: L120 vs L30 (depth 6) & ${+5.1}$ & ${+3.0}$ & ${+6.6}$ & ${+5.3}$ \\
window: L120 vs L60 (depth 6) & ${+2.3}$ & ${+1.0}$ & ${+2.8}$ & ${+3.2}$ \\
window: L120 vs L90 (depth 6) & ${+1.0}$ & ${+0.4}$ & ${+2.4}$ & ${+1.5}$ \\
window: L120 vs L30 (depth 12) & ${+4.7}$ & ${+2.9}$ & ${+3.6}$ & ${+6.6}$ \\
window: L120 vs L60 (depth 12) & ${+1.6}$ & ${+1.0}$ & ${+1.9}$ & ${+1.3}$ \\
window: L120 vs L90 (depth 12) & $+0.4$ & ${+0.2}$ & $-0.2$ & $+0.1$ \\
depth: d6 vs d3 (L30) & $-0.2$ & ${+0.1}$ & $-0.1$ & ${+0.9}$ \\
depth: d12 vs d3 (L30) & $-0.2$ & $0.0$ & ${+1.3}$ & ${-1.4}$ \\
depth: d6 vs d3 (L60) & $-0.2$ & ${0.0}$ & ${-0.6}$ & ${+1.0}$ \\
depth: d12 vs d3 (L60) & $0.0$ & ${-0.2}$ & ${-1.5}$ & ${+2.1}$ \\
depth: d6 vs d3 (L90) & ${-0.4}$ & ${-0.1}$ & ${-1.4}$ & ${+0.7}$ \\
depth: d12 vs d3 (L90) & $-0.2$ & ${-0.1}$ & $-0.4$ & ${+1.3}$ \\
depth: d6 vs d3 (L120) & $+0.2$ & $0.0$ & $+0.1$ & ${+0.7}$ \\
depth: d12 vs d3 (L120) & $-0.3$ & ${-0.1}$ & ${-1.7}$ & $-0.1$ \\
seed: HERMES\_L60\_d3 seed 1 vs seed 0 & $0.0$ & ${-0.1}$ & $-0.3$ & ${+0.6}$ \\
seed: HERMES\_L120\_d3 seed 1 vs seed 0 & $-0.2$ & ${+0.1}$ & ${-0.8}$ & $0.0$ \\
supervised: HERMES vs supervised (L60) & $-0.2$ & ${+0.1}$ & ${+0.8}$ & ${-0.8}$ \\
supervised: HERMES vs supervised (L120) & ${+0.6}$ & $0.0$ & ${+1.3}$ & ${-0.2}$ \\
\bottomrule
\end{tabular}

\end{table*}

\begin{table*}
\centering
\small
\caption{Pre-training ablations for all input windows, i.e., difference of model A and model B (percentage points) in the relative improvement of the pinball loss over constant quantiles on the 16 targets that all models predict, on the fixed test windows. 95\% paired day-block intervals in brackets. (a) Realized-volatility targets and context token, (b) dropout and decision-minute shifts, (c) no masked reconstruction. Model (a)+(b)+(c) has the pre-training setup of \fm{}.}
\label{tab:ablation_full}
\resizebox{\textwidth}{!}{\begin{tabular}{lllll}
\toprule
Comparison (A vs B) & $L=15$ & $L=30$ & $L=60$ & $L=120$ \\
\midrule
(a) vs reference & ${+1.984}$ [$+1.890$, $+2.062$] & ${+1.062}$ [$+0.992$, $+1.131$] & ${+0.594}$ [$+0.538$, $+0.654$] & ${+0.366}$ [$+0.315$, $+0.424$] \\
(b) vs reference & ${+0.110}$ [$+0.087$, $+0.134$] & ${+0.073}$ [$+0.044$, $+0.098$] & $-0.016$ [$-0.046$, $+0.013$] & ${-0.124}$ [$-0.162$, $-0.083$] \\
(c) vs reference & $+0.017$ [$-0.007$, $+0.043$] & ${-0.070}$ [$-0.097$, $-0.041$] & ${-0.071}$ [$-0.101$, $-0.039$] & ${-0.043}$ [$-0.075$, $-0.008$] \\
(a)+(b)+(c) vs reference & ${+2.119}$ [$+2.030$, $+2.198$] & ${+1.208}$ [$+1.138$, $+1.273$] & ${+0.688}$ [$+0.633$, $+0.746$] & ${+0.414}$ [$+0.356$, $+0.474$] \\
(a)+(b)+(c), 25 epochs vs reference & ${+2.115}$ [$+2.028$, $+2.194$] & ${+1.212}$ [$+1.144$, $+1.277$] & ${+0.659}$ [$+0.603$, $+0.721$] & ${+0.361}$ [$+0.293$, $+0.425$] \\
\midrule
(a)+(b)+(c) vs (a) & ${+0.136}$ [$+0.111$, $+0.158$] & ${+0.145}$ [$+0.112$, $+0.177$] & ${+0.093}$ [$+0.049$, $+0.135$] & $+0.048$ [$-0.006$, $+0.099$] \\
(a)+(b)+(c): 25 vs 10 epochs & $-0.004$ [$-0.018$, $+0.012$] & $+0.004$ [$-0.016$, $+0.026$] & $-0.029$ [$-0.060$, $+0.002$] & ${-0.053}$ [$-0.092$, $-0.016$] \\
\bottomrule
\end{tabular}
}

\end{table*}

\section{Comparison with Time-Series Foundation Models}\label{app:tsfm}
Here we describe the setup of the comparison in \cref{sec:tsfm} and report all its results.

\subsection{Setup}
\textit{Models.} We use six pre-trained models from their public checkpoints (\cref{tab:tsfm_models}) without any training on our data (Chronos and TimesFM in float32). Chronos-Bolt and Chronos-2 run with the default settings of their package. TimesFM 2.5 runs with the forecast settings of the examples in its repository (input normalization, continuous quantile head, flip invariance, non-negative forecasts of non-negative series, no quantile crossing), and TimesFM 3.0 with the settings of its benchmark evaluator (symmetric averaging, non-negative forecasts of non-negative series, sorted quantiles). Kronos-small and Kronos-base run with the predictor of their repository (maximum context 512) and the settings of its realized-volatility evaluation, i.e., temperature 0.9, top-$p$ 0.9 and one sampled path per window \cite{shi2026kronos}.

\begin{table*}[!t]
\centering
\small
\caption{Time-series foundation models of the comparison.}
\label{tab:tsfm_models}
\begin{tabular}{lll}
\toprule
Model & Checkpoint (Hugging Face) & Package \\
\midrule
Chronos-Bolt (base) & \texttt{amazon/chronos-bolt-base} & \texttt{chronos-forecasting} 2.3.2 \\
Chronos-2 & \texttt{amazon/chronos-2} & \texttt{chronos-forecasting} 2.3.2 \\
TimesFM 2.5 & \texttt{google/timesfm-2.5-200m-pytorch} & \texttt{timesfm} 3.0.2 \\
TimesFM 3.0 & \texttt{google/timesfm-3.0-pytorch} & \texttt{timesfm} 3.0.2 \\
Kronos-small & \texttt{NeoQuasar/Kronos-small} & repository \texttt{shiyu-coder/Kronos} \\
Kronos-base & \texttt{NeoQuasar/Kronos-base} & repository \texttt{shiyu-coder/Kronos} \\  
\bottomrule
\end{tabular}
\end{table*}

\vspace{0.2cm}\noindent
\textit{Input series.} Chronos and TimesFM are univariate, so every decision window gives two series of 5-minute blocks: the mean squared one-minute log return of the block, in squared basis points per minute (returns inside the session only, a block without a return is missing), and the mean volume per minute of the block. The blocks start at the open of the session (09:30, 09:35, \dots), and every decision minute is at the end of a block. Thus, the future blocks cover exactly the target intervals of the tasks, e.g., the next hour consists of 12 blocks and each 15-minute volume bucket of 3 blocks. The \emph{120-minute} context holds the last 24 blocks. The \emph{five-session} context holds the previous five sessions of the stock that are not on days with flagged data-feed gaps, followed by the session up to $t_0$ (at most 468 blocks), with the volumes of the earlier sessions in the shares of the current session. Every model forecasts the deciles $0.1,\dots,0.9$ of the next 54 blocks, i.e., up to the close for the earliest decision minute.

\vspace{0.2cm}\noindent
\textit{Kronos.} Kronos receives the 5-minute candlesticks of the same blocks with the New York start time of each block. Candlesticks are made from the one-minute bars (the open of the first traded minute, the highest high, the lowest low, the last close and the summed volume). Since our data have no traded value, the amount is approximated by the sum of volume times close. A block without a trade repeats the last close with zero volume, and the blocks before the first trade of a session take its first price. For each window, Kronos samples one path of candlesticks up to the close, i.e., 12 to 54 blocks. The variance of a future block is the squared 5-minute log return of the sampled closes per minute, starting from the last observed close, which follows the realized volatility of the Kronos evaluation, and the volume is the sampled volume per minute. Sampled volumes that are negative or not finite are set to zero. With one sample, all deciles of a block equal the sampled path, so the median-volume variant coincides with the zero-shot forecast.

\vspace{0.2cm}\noindent
\textit{Features.} For four paths of the forecast (the mean of the deciles and the deciles 0.1, 0.5 and 0.9), we compute one feature per target of the tasks: half the log of the mean variance over the next 3, 6 and 12 blocks and over the rest of the session (the log realized volatility, with the floor of the targets), and $\log(1+\cdot)$ of the mean volume per minute of the four 15-minute buckets and of the rest of the session. This gives 36 features. 

\vspace{0.2cm}\noindent
\textit{Methods.} The \emph{zero-shot} forecast of each target is its decile-mean feature. We also report two variants of it: with the volume features of the median decile (\emph{median volume}), and with the volatility level corrected by an affine QLIKE recalibration fitted on the 20,000 early-stopping samples (\emph{recalibrated}). The recalibrated forecast thus uses validation samples. The \emph{linear head} is fitted on the 36 features and the covariates of the other methods, with the loss, the ridge selection and the sample sizes and seeds of the head. The zero-shot forecasts do not depend on the sample size, and at every sample size they are compared with the other methods on the same test samples and with the same paired day-block bootstrap.

\subsection{Results}
\Cref{tab:tsfm_full} reports the test errors of all methods with all training samples, and \cref{tab:tsfm_skill} the relative improvement of fine-tuned \fm{} over the zero-shot forecasts and the heads with 10,000 samples and with all samples.

\vspace{0.2cm}\noindent
\textit{Context.} With 120 minutes of context, the zero-shot forecasts of all six models are worse than the HAR-type model on all four metrics, and the heads on the forecasts of Chronos and TimesFM are slightly better than the HAR-type model on next-hour volatility prediction, while those on the forecasts of Kronos are worse. With five sessions, the zero-shot volatility forecasts of TimesFM 2.5 and 3.0 are on par with the HAR-type model for the next hour, and on par with or significantly better than it for the rest of the day. The heads on these forecasts are significantly better than the HAR-type model on both volatility tasks, whereas all zero-shot volume forecasts remain significantly worse.

\vspace{0.2cm}\noindent
\textit{Calibration.} The recalibration changes the zero-shot volatility error of TimesFM with five sessions little and that of Chronos-2 much, so the level of the TimesFM forecasts is close to that of the realized volatility. With all samples, the head on TimesFM 3.0 with five sessions is the method closest to fine-tuned \fm{} on next-hour volatility prediction, and fine-tuned \fm{} is significantly better than it and than all recalibrated forecasts.

\vspace{0.2cm}\noindent
\textit{Kronos.} The zero-shot volume forecasts of Kronos are in the range of the other models, and with five sessions only Chronos-2 is better on rest-of-day volume prediction, but the volatility forecasts of Kronos are far worse (\cref{tab:tsfm_full}). The affine recalibration of the volatility level, which uses only validation samples, removes most of the difference between the next-hour volatility errors of the zero-shot Kronos forecasts and those of the HAR-type model, with both contexts. Thus, a large part of the error of the Kronos volatility forecasts is in their level. Still, the recalibrated forecasts and the heads remain behind the HAR-type model.

\vspace{0.2cm}\noindent
\textit{Median volume.} The absolute error is minimized by the median of the target, so we also evaluated the volume forecasts of the median decile. For Chronos and TimesFM, they are worse than those of the decile mean for every model and context, except for Chronos-Bolt with both contexts on the next hour. A likely reason is that the targets are means over 3 to 54 blocks: the median of such a mean typically lies above the mean of the block medians when the block volumes are right-skewed, and more so for longer intervals. We report the decile-mean forecast as the zero-shot forecast, which was also the variant that we specified before the first evaluation.

\vspace{0.2cm}\noindent
\textit{Training set sizes.} On next-hour volatility prediction, fine-tuned \fm{} and the forecast head are significantly better than zero-shot TimesFM 2.5 with five sessions at both sample sizes. With 10,000 samples, the heads on Chronos-2, TimesFM 2.5 and 3.0 with five sessions are on par with the best baseline on next-hour volatility prediction, and all other heads are significantly worse. With all samples, only the head on TimesFM 3.0 with five sessions is on par with the best baseline, and all other heads are significantly worse.

\begin{table*}
\centering
\small
\caption{Test error of the time-series foundation models with both contexts and all variants, with all samples for the heads, next to the reference rows of \cref{tab:methods} (mean over 3 seeds. Volatility prediction: QLIKE, volume prediction: MAE). Zero-shot: decile mean (for Kronos, the sampled path). Median volume: decile mean for volatility and median decile for volume. Recalibrated: decile mean with the affine QLIKE recalibration of the volatility level. The best result is in bold and the second-best result is underlined.}
\label{tab:tsfm_full}
\begin{tabular}{l rrrr}
\toprule
 & \multicolumn{2}{c}{Next 60 minutes} & \multicolumn{2}{c}{Rest of the day} \\
\cmidrule(lr){2-3}\cmidrule(lr){4-5}
Method & Volatility $\downarrow$ & Volume $\downarrow$ & Volatility $\downarrow$ & Volume $\downarrow$ \\
\midrule
HAR linear, 120 min & 0.1450 & 0.3691 & 0.1273 & 0.2576 \\
Best baseline & 0.1362 & 0.3597 & 0.1161 & 0.2473 \\
\midrule
Chronos-Bolt (base), 120 min, zero-shot & 0.2319 & 0.4943 & 0.2537 & 0.5730 \\
Chronos-Bolt (base), 120 min, zero-shot, median volume & 0.2319 & 0.4910 & 0.2537 & 0.6927 \\
Chronos-Bolt (base), 120 min, zero-shot, recalibrated & 0.2046 & 0.4943 & 0.2081 & 0.5730 \\
Chronos-Bolt (base), 120 min, linear head & 0.1445 & 0.3655 & 0.1253 & 0.2565 \\
Chronos-Bolt (base), 5 sessions, zero-shot & 0.1676 & 0.4806 & 0.1622 & 0.5406 \\
Chronos-Bolt (base), 5 sessions, zero-shot, median volume & 0.1676 & 0.4712 & 0.1622 & 0.6448 \\
Chronos-Bolt (base), 5 sessions, zero-shot, recalibrated & 0.1646 & 0.4806 & 0.1547 & 0.5406 \\
Chronos-Bolt (base), 5 sessions, linear head & 0.1436 & 0.3685 & 0.1195 & 0.2634 \\
Chronos-2, 120 min, zero-shot & 0.2233 & 0.4768 & 0.2591 & 0.5932 \\
Chronos-2, 120 min, zero-shot, median volume & 0.2233 & 0.4793 & 0.2591 & 0.7082 \\
Chronos-2, 120 min, zero-shot, recalibrated & 0.1990 & 0.4768 & 0.2044 & 0.5932 \\
Chronos-2, 120 min, linear head & 0.1444 & 0.3661 & 0.1246 & 0.2593 \\
Chronos-2, 5 sessions, zero-shot & 0.1922 & 0.3904 & 0.1662 & 0.3281 \\
Chronos-2, 5 sessions, zero-shot, median volume & 0.1922 & 0.3950 & 0.1662 & 0.4077 \\
Chronos-2, 5 sessions, zero-shot, recalibrated & 0.1596 & 0.3904 & 0.1382 & 0.3281 \\
Chronos-2, 5 sessions, linear head & 0.1394 & 0.3600 & 0.1138 & \textbf{0.2424} \\
TimesFM 2.5, 120 min, zero-shot & 0.2088 & 0.4589 & 0.2342 & 0.6720 \\
TimesFM 2.5, 120 min, zero-shot, median volume & 0.2088 & 0.4712 & 0.2342 & 0.7503 \\
TimesFM 2.5, 120 min, zero-shot, recalibrated & 0.1834 & 0.4589 & 0.1794 & 0.6720 \\
TimesFM 2.5, 120 min, linear head & 0.1423 & 0.3647 & 0.1224 & 0.2575 \\
TimesFM 2.5, 5 sessions, zero-shot & 0.1438 & 0.4308 & 0.1217 & 0.5232 \\
TimesFM 2.5, 5 sessions, zero-shot, median volume & 0.1438 & 0.4344 & 0.1217 & 0.6592 \\
TimesFM 2.5, 5 sessions, zero-shot, recalibrated & 0.1433 & 0.4308 & 0.1198 & 0.5232 \\
TimesFM 2.5, 5 sessions, linear head & 0.1392 & 0.3617 & \underline{0.1133} & 0.2515 \\
TimesFM 3.0, 120 min, zero-shot & 0.1990 & 0.4638 & 0.2220 & 0.6070 \\
TimesFM 3.0, 120 min, zero-shot, median volume & 0.1990 & 0.4700 & 0.2220 & 0.7041 \\
TimesFM 3.0, 120 min, zero-shot, recalibrated & 0.1831 & 0.4638 & 0.1862 & 0.6070 \\
TimesFM 3.0, 120 min, linear head & 0.1437 & 0.3664 & 0.1241 & 0.2595 \\
TimesFM 3.0, 5 sessions, zero-shot & 0.1457 & 0.4068 & 0.1228 & 0.4269 \\
TimesFM 3.0, 5 sessions, zero-shot, median volume & 0.1457 & 0.4098 & 0.1228 & 0.5563 \\
TimesFM 3.0, 5 sessions, zero-shot, recalibrated & 0.1438 & 0.4068 & 0.1208 & 0.4269 \\
TimesFM 3.0, 5 sessions, linear head & 0.1378 & 0.3597 & \textbf{0.1130} & 0.2508 \\
Kronos-small, 120 min, zero-shot & 3.5140 & 0.4630 & 3.5152 & 0.5690 \\
Kronos-small, 120 min, zero-shot, median volume & 3.5140 & 0.4630 & 3.5152 & 0.5690 \\
Kronos-small, 120 min, zero-shot, recalibrated & 0.3037 & 0.4630 & 0.2675 & 0.5690 \\
Kronos-small, 120 min, linear head & 0.1529 & 0.3710 & 0.1327 & 0.2602 \\
Kronos-small, 5 sessions, zero-shot & 0.8515 & 0.4351 & 0.5635 & 0.3597 \\
Kronos-small, 5 sessions, zero-shot, median volume & 0.8515 & 0.4351 & 0.5635 & 0.3597 \\
Kronos-small, 5 sessions, zero-shot, recalibrated & 0.3379 & 0.4351 & 0.3027 & 0.3597 \\
Kronos-small, 5 sessions, linear head & 0.1534 & 0.3681 & 0.1322 & 0.2490 \\
Kronos-base, 120 min, zero-shot & 3.1359 & 0.4602 & 2.9463 & 0.5070 \\
Kronos-base, 120 min, zero-shot, median volume & 3.1359 & 0.4602 & 2.9463 & 0.5070 \\
Kronos-base, 120 min, zero-shot, recalibrated & 0.3125 & 0.4602 & 0.2873 & 0.5070 \\
Kronos-base, 120 min, linear head & 0.1528 & 0.3720 & 0.1326 & 0.2618 \\
Kronos-base, 5 sessions, zero-shot & 0.8774 & 0.4388 & 0.6256 & 0.3535 \\
Kronos-base, 5 sessions, zero-shot, median volume & 0.8774 & 0.4388 & 0.6256 & 0.3535 \\
Kronos-base, 5 sessions, zero-shot, recalibrated & 0.3513 & 0.4388 & 0.3615 & 0.3535 \\
Kronos-base, 5 sessions, linear head & 0.1534 & 0.3687 & 0.1318 & 0.2516 \\
\midrule
\fm{}, linear head & \underline{0.1333} & \underline{0.3519} & 0.1163 & 0.2450 \\
\fm{}, fine-tuned & \textbf{0.1330} & \textbf{0.3515} & 0.1148 & \underline{0.2445} \\
\bottomrule
\end{tabular}

\end{table*}

\begin{table*}
\centering
\small
\caption{Relative improvement (\%) of fine-tuned \fm{} ($L=120$, depth 3) over the zero-shot forecasts and the heads of the time-series foundation models on next-hour volatility and volume prediction, with 10,000 samples and with all samples (mean over 3 seeds. 95\% paired day-block intervals in brackets). A positive value means that \fm{} is better.}
\label{tab:tsfm_skill}
\resizebox{\textwidth}{!}{\begin{tabular}{lllll}
\toprule
 & \multicolumn{2}{c}{10{,}000 samples} & \multicolumn{2}{c}{all samples} \\
\cmidrule(lr){2-3}\cmidrule(lr){4-5}
\fm{} (L120\_d3), fine-tuned, vs & Volatility & Volume & Volatility & Volume \\
\midrule
Chronos-Bolt (base), 120 min, zero-shot & ${+40.5}$ {\scriptsize[$+38.3$, $+42.7$]} & ${+26.2}$ {\scriptsize[$+25.8$, $+26.6$]} & ${+42.6}$ {\scriptsize[$+40.4$, $+44.8$]} & ${+28.9}$ {\scriptsize[$+28.6$, $+29.3$]} \\
Chronos-Bolt (base), 120 min, linear head & ${+5.4}$ {\scriptsize[$+3.7$, $+7.0$]} & ${+0.5}$ {\scriptsize[$+0.3$, $+0.6$]} & ${+8.0}$ {\scriptsize[$+6.3$, $+9.5$]} & ${+3.8}$ {\scriptsize[$+3.6$, $+4.0$]} \\
Chronos-Bolt (base), 5 sessions, zero-shot & ${+17.8}$ {\scriptsize[$+16.3$, $+19.3$]} & ${+24.1}$ {\scriptsize[$+23.7$, $+24.5$]} & ${+20.7}$ {\scriptsize[$+19.1$, $+22.3$]} & ${+26.9}$ {\scriptsize[$+26.5$, $+27.2$]} \\
Chronos-Bolt (base), 5 sessions, linear head & ${+4.8}$ {\scriptsize[$+3.4$, $+6.1$]} & ${+1.4}$ {\scriptsize[$+1.2$, $+1.6$]} & ${+7.4}$ {\scriptsize[$+6.0$, $+8.7$]} & ${+4.6}$ {\scriptsize[$+4.4$, $+4.8$]} \\
Chronos-2, 120 min, zero-shot & ${+38.2}$ {\scriptsize[$+36.1$, $+40.4$]} & ${+23.5}$ {\scriptsize[$+23.1$, $+23.8$]} & ${+40.4}$ {\scriptsize[$+38.3$, $+42.7$]} & ${+26.3}$ {\scriptsize[$+26.0$, $+26.6$]} \\
Chronos-2, 120 min, linear head & ${+5.6}$ {\scriptsize[$+3.8$, $+7.2$]} & ${+0.7}$ {\scriptsize[$+0.5$, $+0.9$]} & ${+7.9}$ {\scriptsize[$+6.3$, $+9.3$]} & ${+4.0}$ {\scriptsize[$+3.8$, $+4.2$]} \\
Chronos-2, 5 sessions, zero-shot & ${+28.3}$ {\scriptsize[$+25.1$, $+31.1$]} & ${+6.5}$ {\scriptsize[$+6.1$, $+7.0$]} & ${+30.8}$ {\scriptsize[$+27.6$, $+33.7$]} & ${+10.0}$ {\scriptsize[$+9.5$, $+10.4$]} \\
Chronos-2, 5 sessions, linear head & ${+1.9}$ {\scriptsize[$+0.8$, $+3.2$]} & ${-1.0}$ {\scriptsize[$-1.3$, $-0.8$]} & ${+4.6}$ {\scriptsize[$+3.3$, $+5.8$]} & ${+2.4}$ {\scriptsize[$+2.2$, $+2.6$]} \\
TimesFM 2.5, 120 min, zero-shot & ${+34.0}$ {\scriptsize[$+31.9$, $+36.0$]} & ${+20.5}$ {\scriptsize[$+20.2$, $+20.8$]} & ${+36.3}$ {\scriptsize[$+34.3$, $+38.4$]} & ${+23.4}$ {\scriptsize[$+23.1$, $+23.7$]} \\
TimesFM 2.5, 120 min, linear head & ${+4.0}$ {\scriptsize[$+2.5$, $+5.5$]} & ${+0.2}$ {\scriptsize[$0.0$, $+0.4$]} & ${+6.5}$ {\scriptsize[$+5.2$, $+7.9$]} & ${+3.6}$ {\scriptsize[$+3.4$, $+3.8$]} \\
TimesFM 2.5, 5 sessions, zero-shot & ${+4.1}$ {\scriptsize[$+2.3$, $+6.0$]} & ${+15.3}$ {\scriptsize[$+15.0$, $+15.6$]} & ${+7.5}$ {\scriptsize[$+5.6$, $+9.3$]} & ${+18.4}$ {\scriptsize[$+18.1$, $+18.7$]} \\
TimesFM 2.5, 5 sessions, linear head & ${+2.0}$ {\scriptsize[$+0.4$, $+3.5$]} & ${-0.4}$ {\scriptsize[$-0.5$, $-0.2$]} & ${+4.4}$ {\scriptsize[$+2.9$, $+5.9$]} & ${+2.8}$ {\scriptsize[$+2.7$, $+3.0$]} \\
TimesFM 3.0, 120 min, zero-shot & ${+30.7}$ {\scriptsize[$+28.7$, $+32.7$]} & ${+21.3}$ {\scriptsize[$+21.0$, $+21.7$]} & ${+33.2}$ {\scriptsize[$+31.2$, $+35.0$]} & ${+24.2}$ {\scriptsize[$+23.9$, $+24.5$]} \\
TimesFM 3.0, 120 min, linear head & ${+5.3}$ {\scriptsize[$+3.7$, $+6.8$]} & ${+0.7}$ {\scriptsize[$+0.6$, $+0.9$]} & ${+7.5}$ {\scriptsize[$+6.0$, $+8.8$]} & ${+4.1}$ {\scriptsize[$+3.9$, $+4.2$]} \\
TimesFM 3.0, 5 sessions, zero-shot & ${+5.4}$ {\scriptsize[$+2.8$, $+7.9$]} & ${+10.3}$ {\scriptsize[$+10.0$, $+10.6$]} & ${+8.7}$ {\scriptsize[$+6.1$, $+11.2$]} & ${+13.6}$ {\scriptsize[$+13.3$, $+13.9$]} \\
TimesFM 3.0, 5 sessions, linear head & ${+1.4}$ {\scriptsize[$+0.1$, $+2.5$]} & ${-1.0}$ {\scriptsize[$-1.2$, $-0.8$]} & ${+3.4}$ {\scriptsize[$+2.2$, $+4.7$]} & ${+2.3}$ {\scriptsize[$+2.1$, $+2.4$]} \\
Kronos-small, 120 min, zero-shot & ${+96.1}$ {\scriptsize[$+95.9$, $+96.2$]} & ${+21.2}$ {\scriptsize[$+20.9$, $+21.5$]} & ${+96.2}$ {\scriptsize[$+96.0$, $+96.4$]} & ${+24.1}$ {\scriptsize[$+23.9$, $+24.3$]} \\
Kronos-small, 120 min, linear head & ${+10.8}$ {\scriptsize[$+8.6$, $+12.8$]} & ${+1.9}$ {\scriptsize[$+1.6$, $+2.1$]} & ${+13.0}$ {\scriptsize[$+10.8$, $+14.9$]} & ${+5.2}$ {\scriptsize[$+5.0$, $+5.5$]} \\
Kronos-small, 5 sessions, zero-shot & ${+83.8}$ {\scriptsize[$+83.2$, $+84.5$]} & ${+16.1}$ {\scriptsize[$+15.9$, $+16.4$]} & ${+84.4}$ {\scriptsize[$+83.8$, $+85.1$]} & ${+19.2}$ {\scriptsize[$+19.0$, $+19.5$]} \\
Kronos-small, 5 sessions, linear head & ${+11.2}$ {\scriptsize[$+9.0$, $+13.4$]} & ${+1.1}$ {\scriptsize[$+0.9$, $+1.4$]} & ${+13.3}$ {\scriptsize[$+11.1$, $+15.3$]} & ${+4.5}$ {\scriptsize[$+4.3$, $+4.7$]} \\
Kronos-base, 120 min, zero-shot & ${+95.6}$ {\scriptsize[$+95.4$, $+95.8$]} & ${+20.7}$ {\scriptsize[$+20.5$, $+21.0$]} & ${+95.8}$ {\scriptsize[$+95.6$, $+95.9$]} & ${+23.6}$ {\scriptsize[$+23.4$, $+23.9$]} \\
Kronos-base, 120 min, linear head & ${+10.7}$ {\scriptsize[$+8.6$, $+12.7$]} & ${+2.2}$ {\scriptsize[$+1.9$, $+2.4$]} & ${+13.0}$ {\scriptsize[$+10.9$, $+14.9$]} & ${+5.5}$ {\scriptsize[$+5.3$, $+5.7$]} \\
Kronos-base, 5 sessions, zero-shot & ${+84.3}$ {\scriptsize[$+83.7$, $+84.9$]} & ${+16.9}$ {\scriptsize[$+16.6$, $+17.1$]} & ${+84.8}$ {\scriptsize[$+84.3$, $+85.5$]} & ${+19.9}$ {\scriptsize[$+19.7$, $+20.1$]} \\
Kronos-base, 5 sessions, linear head & ${+11.1}$ {\scriptsize[$+8.9$, $+13.2$]} & ${+1.3}$ {\scriptsize[$+1.1$, $+1.5$]} & ${+13.3}$ {\scriptsize[$+11.1$, $+15.3$]} & ${+4.7}$ {\scriptsize[$+4.4$, $+4.9$]} \\
\bottomrule
\end{tabular}
}

\end{table*}

\section{The Name HERMES}\label{app:name}
\fm{} stands for \textit{Heterogeneous Econometric Representation Model for Efficient Signals}. The name also refers to Hermes, the Greek god associated with trade and merchants, the messenger of the gods, and the protector of travelers and herds, who was renowned for his speed. Hermes’ staff, the caduceus, became a traditional symbol of heralds, negotiation, and commerce. These roles match the setting of this paper. In today’s electronic markets, each stock trade recorded by the relevant data feed contributes to the corresponding one-minute bar, while the volatility and volume that \fm{} forecasts are central to trade execution and risk control. Like a messenger, \fm{} turns the most recent minutes of a stock into signals for the next hour and the rest of the trading session, operating at the timescale of intraday trading. A single model serves heterogeneous stocks and tasks, much as Hermes was associated with multiple domains, including trade, travel, and herding. Similarly, \fm{} operates across stocks with very different prices, volatility, and volume, and transfers the representations learned during pre-training to several downstream tasks.

\bibliographystyle{IEEEtran}
\bibliography{references}

\end{document}